%% file: main.tex
\pdfoutput=1
\RequirePackage[svgnames,table]{xcolor}
\PassOptionsToPackage{hyphens}{url}%
\documentclass[11pt,letterpaper]{ruasurvey}

\input{preamble}

\usepackage{placeins}
\usepackage{needspace}
\renewcommand{\titlefont}{\centering\color{ruaaccent}\normalfont\bfseries\fontsize{16}{20}\selectfont}

\title{The Big Sleep Theory: When to Sleep in the Era of AI?}
\runningtitle{The Big Sleep Theory: When to Sleep in the Era of AI?}


\author{Zhiyang Liu$^{*}$ \qquad Rui Zheng$^{*}$}
\makeatletter
\g@addto@macro\ps@firststyle{\fancyfoot[L]{\footerfont $^{*}$Equal contribution. E-mail:
  \href{mailto:zhiyang@u.nus.edu}{zhiyang@u.nus.edu},
  \href{mailto:rui_zheng@mymail.sutd.edu.sg}{rui\_zheng@mymail.sutd.edu.sg}}}
\makeatother

\hypersetup{pdftitle={The Big Sleep Theory: When to Sleep in the Era of AI?},
  pdfauthor={Zhiyang Liu, Rui Zheng},pdfsubject={When to wait for better AI and when to start now}}
\begin{document}
\begin{abstract}
The Big Sleep Theory is a popular idea: AI is improving so fast that people should stop working hard, go to sleep, and wait for the next AI to do the work. We turn this idea into a model and test it on public data. We find that the theory is right for some work, but only for a limited time: a smart sleeper knows when to wake up. AI does become better and cheaper, with the price of a fixed capability halving every 2.5 months, but not all effort is wasted: in our cases from 2026, problem statements, verified proofs and data carried over to new models (portable work), whereas trained weights did not (tied work). To say when sleeping pays, we turn the theory into a theorem. The Big Sleep Theorem states that a team working alone should sleep until better AI has reduced its project to a threshold size, and then start. The threshold depends on how fast AI improves, how tied the work is to the model it starts on, and how costly effort is. All else equal, portable work should start sooner than tied work, because it benefits from better AI even after it starts. On 34 price histories, this rule captures 71--82\% of the best possible saving for tied work, compared with 27--47\% for a start date fixed in advance. In a race on portable work, a team that sleeps as long as it would alone loses to a rival that starts earlier, so both start early, and their extra effort can cost nearly as much as winning is worth. Our advice, at the past pace of AI, is to sleep on tied work that would take more than about seven months with today's tools, and to start now on portable work, such as data and evaluations, unless effort is costly.
\end{abstract}

\maketitle

\makeatletter\global\advance\@colht by 14pt\global\advance\@colroom by 14pt\global\vsize=\@colroom\makeatother
\begin{figure}[!b]
  \centering
  \includegraphics{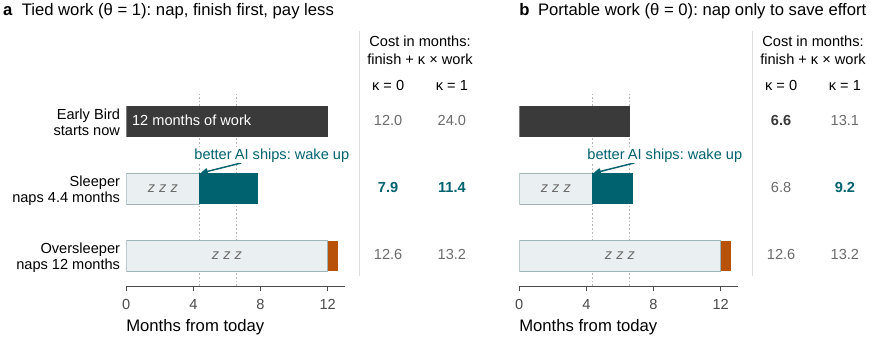}%
  \caption{\textbf{When to wake up.} Three teams face the same job, 12 months of work with today's AI; dotted lines mark releases of better AI in a typical simulated future. Light bars are sleep, solid bars are work. Tied work ($\theta=1$) stays on the AI it starts with; portable work ($\theta=0$) gains from every later release. Cost is the finish month plus $\kappa$, the price of effort, times the months worked (lowest in bold). The Sleeper wakes once a release shrinks the job to the size in Theorem~\ref{thm:jump}: 7.2 months ($\kappa=0$) or 3.6 ($\kappa=1$) for tied work, and 5.7 ($\kappa=1$) for portable work, which should start now if $\kappa=0$. Here the release at month 4.4 cuts the job to 3.5 months. In (a) the Sleeper finishes at month $4.4+3.5=7.9$, at a cost of $7.9+3.5=11.4$ for $\kappa=1$. In (b) the release at month 6.6 also cuts the work left, from 1.3 to 0.2 months, so the Sleeper finishes at month $6.6+0.2=6.8$, at a cost of $6.8+2.4=9.2$ for $\kappa=1$.}
  \label{fig:concept}
\end{figure}

\iftoc
\clearpage
\papercontents
\fi

\section{Introduction}
\label{sec:intro}

Late in 2026, an idea called the Big Sleep Theory spread from Chinese social media to Silicon Valley \citep{aiera2026sleep}. AI now improves so fast, it says, that the best plan is to look after your health, go to sleep, and wait for the next model to do the work. It began as a meme, but people act on it. In December the creator of Claude Code wrote that people on his team were ``deferring work to the future'', putting off features for a month or two because a more capable model would build them better and faster \citep{cherny2026techcredit}. If the theory is right, much of today's effort is wasted; if it is wrong, those who follow it will fall behind. So far it has spread mostly on anecdotes. This paper gives it evidence.

The question behind the theory is an old one: when tools keep improving, is it better to start now or to wait? In A.\,E.\ van Vogt's 1944 story \emph{Far Centaurus}, astronauts sleep through a centuries-long voyage, only to find that people who left later on faster ships arrived first. In 1999, astronomers worked out the answer for computers: with hardware doubling in speed every 18 months, a calculation that would take more than about 26 months should wait, because a faster machine bought later will finish it sooner \citep{gottbrath1999}. \citet{mollick2024} brought this ``wait calculation'' to AI, and \citet{paleka2025} advised researchers to delay engineering-heavy projects. What is new is the speed. The price of a fixed AI capability now halves every 2.5 months (Section~\ref{sec:growth}), so the question reaches everyday research and engineering.

At this speed, the case for sleeping is real. In 2024, Kevin Buzzard and colleagues at Imperial College London began a five-year, publicly funded project to teach the Lean proof checker a modern proof of Fermat's Last Theorem \citep{flt2024}. In September 2026, about two years in, an AI model at Anthropic produced a complete computer-checked proof in 11 days \citep{anthropic2026flt}. Two months later Claude Fable 5.2 did it again in 30 hours \citep{anthropic2026fable52}. The AI finished about three years before the project's funding was due to end (Figure~\ref{fig:stories}a). Yet the human work was not wasted: the AI proof reused pieces of it \citep{anthropic2026flt}.

Other fields show the same two sides. Progress is fast: in the ten weeks between Claude Fable 5.1 and Fable 5.2, scores rose from 28\% to 65\% on simulated robot tasks, from 44 to 84 on computer-aided design and from 18\% to 41\% on real paid freelance projects \citep{anthropic2026fable52}. Of 68 open problems from Paul Erd\H{o}s's collection, the best AI solved none in August 2026 and 37\% in December \citep{adamczewski2026fme,epoch2026ada}. But early work is not always wasted: in our 2026 stories (Section~\ref{sec:stories}), some of it carried over to the new AI and some did not.

The difference lies in the work itself. Some work is tied to the model it starts on, like a robot policy stored in trained weights, and gains nothing from the next model. Other work is portable, like a scaffold of prompts and tools: it moves to each new model and gains from every release, even while under way. In our stories, portable work carried over and tied work did not. It also matters whether only the finish date counts, or each month of work also costs money. In Figure~\ref{fig:concept}, three teams face the same 12-month job: the Early Bird starts today, the Sleeper naps until better AI arrives, and the Oversleeper naps a year. For tied work the Sleeper finishes first and, when effort is costly, also pays the least (Figure~\ref{fig:concept}a). For portable work with free effort a nap only delays; when effort is costly, the Sleeper finishes later but pays less (Figure~\ref{fig:concept}b).

Which work should wait, then, and for how long? We prove a rule and test it on public data.

\begin{answerbox}[Our answer]
The Big Sleep Theory is right for some work, and only for a while. Sleep on work that is stored in model weights or tied to fixed hardware if it would take more than about seven months with today's tools, and wake up once better AI has made it small enough. Start now on portable work such as scaffolds, data and evaluations, unless effort is costly.
\end{answerbox}

\paragraph{Our contributions.} We turn a popular idea into a theory and test it on data.
\begin{itemize}[nosep,leftmargin=*]
\item \textbf{A model of when to wait} (Section~\ref{sec:backtest}). Earlier wait calculations mostly assume that work stays tied to the tools it starts with. We add work that moves partly or fully to new models, effort that is costly, and AI that improves in releases.
\item \textbf{The Big Sleep Theorem} (Theorems~\ref{thm:solo} and~\ref{thm:jump}). We prove that a team working alone should sleep until better AI has shrunk its project to a threshold size, and we show how to compute that size. At the past pace of AI, a month of waiting saves on average about 14\% of a tied project, so the threshold is about seven months when only the finish date matters.
\item \textbf{Evidence from public data} (Sections~\ref{sec:stories}--\ref{sec:shelf}). We measure how fast AI gets cheaper and how much specialized coding work carries over to new models. On 34 price histories, our rule captures 71--82\% of the best possible saving for tied work, against 27--47\% for a fixed start date.
\item \textbf{A theory of racing} (Section~\ref{sec:race}, Theorem~\ref{thm:race}). We show that competition hardly changes the answer for tied work, but that on portable work rivals start early and can spend nearly as much as winning is worth.
\item \textbf{A playbook} (Section~\ref{sec:sleep}). We turn the results into a table that tells a team when to start.
\end{itemize}
Proofs, numerical checks and further results are in the appendix.

\paragraph{Related work.} \emph{Wait calculations.} When tools keep improving, starting later can mean finishing sooner. \citet{gottbrath1999} showed that, under Moore's law, a computation that would take more than 26 months should wait for better computers. \citet{kennedy2006} and \citet{heller2017} asked the same question about launching interstellar probes, and \citet{sevilla2022} and \citet{emberson2025} used similar reasoning to bound the length of AI training runs. In these studies the work mostly keeps the tools it starts with, although \citet{sevilla2022} also consider replacing hardware during a run. We let any share of the work move to new models, make effort costly, and let AI improve in releases.

\emph{Adoption of new technology.} Firms may delay adopting a technology when they expect a better one soon \citep{rosenberg1976,balcer1984}. Later models let new technologies arrive at random times \citep{farzin1998} or at a rate that changes \citep{hagspiel2015}. Related work studies the option value of waiting \citep{dixit1994} and games between adopters \citep{reinganum1981,fudenberg1985}. These models ask when a firm should switch to a new technology. We ask when a team should start a project that shrinks as AI improves, so our answer is a project size.

\emph{Waiting for AI.} \citet{mollick2024} and \citet{paleka2025} discussed when it makes sense to wait for better AI, without a formal model. \citet{tewari2026} models a firm that can deploy an AI system now, run a pilot or wait, and shows that it should deploy now if the system can absorb enough of later AI progress. This condition is close to our portable work, but the paper uses illustrative numbers and does not model rivals' decisions. We ask when to sleep and when to wake up, and we test the answer on past AI prices.

\emph{Races.} Our race model builds on R\&D races \citep{loury1979,dasgupta1980,katz1987} and all-pay contests \citep{hillman1989,baye1996,che1998,siegel2009,konrad2009}, and our copying result on the war of attrition \citep{hendricks1988,bolton1999}. In our model, the effect of competition depends on how much of the work carries over to new models.

\section{Big Sleep Stories from 2026}
\label{sec:stories}

\begin{figure*}[t]
\centering
\includegraphics[width=\textwidth]{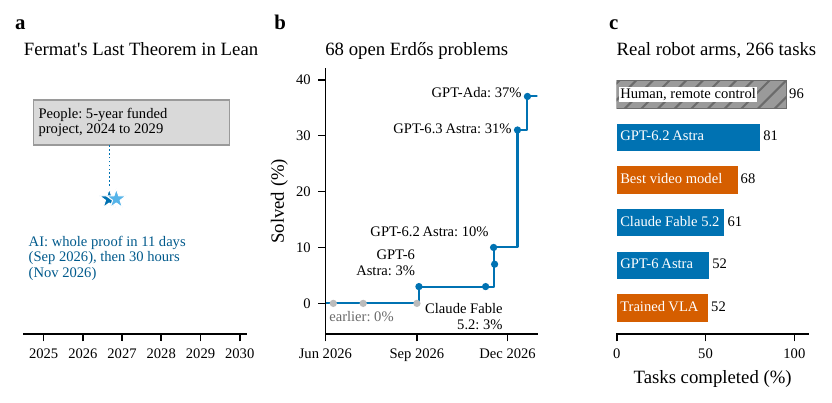}
\vspace{-14pt}
\caption{\textbf{Three 2026 stories in numbers.} (a) Formalizing Fermat's Last Theorem in Lean: a five-year funded project began in 2024 \citep{flt2024}; an AI model completed the proof in 11 days in September 2026 \citep{anthropic2026flt} and Claude Fable 5.2 in 30 hours in November \citep{anthropic2026fable52}. (b) Share of 68 open Erd\H{o}s problems that each model proves or disproves in Lean, one attempt of \$300 per problem, by release date; line: best so far (Gemini 4 Neon, 7\%, unlabeled; GPT-Ada is a limited preview) \citep{adamczewski2026fme,epoch2026gpt63,epoch2026ada}. (c) Share of 266 household instructions completed on real Franka robot arms; trained policies in orange, general models with no robot training in blue \citep{arkhangelskiy2026phail}.}
\label{fig:stories}
\vspace{-6pt}
\end{figure*}

\begin{table*}[t]
\centering
\footnotesize
\caption{\textbf{Six Big Sleep stories from 2026.} In each, people or a purpose-built system worked on a problem first, and a general AI model later did the job. The last column is the part of the early work that the general model used.}
\label{tab:stories}
\setlength{\tabcolsep}{4pt}
\begin{tabularx}{\textwidth}{@{}>{\raggedright\arraybackslash}p{1.9cm}>{\raggedright\arraybackslash}X>{\raggedright\arraybackslash}X>{\raggedright\arraybackslash}p{3.6cm}@{}}
\toprule
Field & What people did first & What a general model did later & What carried over\\
\midrule
Mathematics: checking a proof & 2024: a five-year funded project to formalize Fermat's Last Theorem in Lean \citep{flt2024} & Sep 2026: an internal Claude model wrote a complete proof in 11 days; Nov 2026: Claude Fable 5.2, in 30 hours \citep{anthropic2026flt,anthropic2026fable52} & pieces of the project, and the Mathlib library\\
\addlinespace
Mathematics: open problems & problems posed by Erd\H{o}s and others from 1931 on; the test set holds 68 still open in August 2026 & Sep 2026: GPT-6 Astra solved 3\% of the set and, in extra attempts outside the test, disproved Erd\H{o}s's 1931 ``first serious problem''; Dec 2026: GPT-6.3 Astra solved 31\% and GPT-Ada 37\% \citep{adamczewski2026fme,epoch2026gpt63,epoch2026ada} & the problem list and its Lean statements, which became the test\\
\addlinespace
Physics & a black-hole calculation for small universes, set up in 2003 but too laborious to finish & Nov 2026: Claude Fable 5.2 completed it, largely on its own \citep{anthropic2026fable52} & the 2003 formulation of the problem\\
\addlinespace
Robotics: touch & Jul 2026: $N_0$-TWAM, a tactile robot model pretrained on 128 H800 GPUs and trained per task \citep{neote2026twam} & Sep 2026: GPT-6 Astra, with frozen weights, averaged 93.8\% on the same five simulated tasks against 84.6\% \citep{wang2026tactile} & 40 expert demonstrations per task, summarized as text\\
\addlinespace
Robotics: real arms & 2025--2026: policies trained on robot data, such as $\pi_{0.5}$ \citep{pi05} & Dec 2026 report: GPT-6.2 Astra completed 81\% of 266 real tasks, against 68\% for the best trained policy and 52\% for $\pi_{0.5}$ \citep{arkhangelskiy2026phail} & the arms, cameras and motion controller\\
\addlinespace
Medicine & clinical AI tools built on curated medical literature (OpenEvidence, UpToDate Expert AI) & 2026: three general models scored higher on 500 exam questions and in a blinded review of 100 real physician queries \citep{vishwanath2026} & not reported in the study\\
\bottomrule
\end{tabularx}
\vspace{-6pt}
\end{table*}

In each of the six cases in Table~\ref{tab:stories}, a general AI model did a job that people or a purpose-built system had worked on first. How fast did it catch up, and what was the early work still worth?

\emph{Catching up took months.} The tactile robot model $N_0$-TWAM was posted in late July 2026. GPT-6 Astra was released less than six weeks later and, with its weights frozen, beat it on the same five simulated tasks \citep{wang2026tactile}. On real robot arms, GPT-6 Astra, released in September, completed 52\% of the tasks; GPT-6.2 Astra, released in November, completed 81\%, more than any trained policy (Figure~\ref{fig:stories}c). Models released before September solved none of 68 open Erd\H{o}s problems; by 21 December the best model had solved 37\% (Figure~\ref{fig:stories}b).

\emph{Problem statements, checked proofs and data carried over; trained weights did not.} The AI proof of Fermat's Last Theorem adapted pieces of the human project and built on the Mathlib library \citep{anthropic2026flt}. Claude Fable 5.2's 30-hour run started from 60 target statements and 47 proved lemmas of the earlier AI proof \citep{anthropic2026fable52}. The Erd\H{o}s problems, collected by people and written in Lean, became a test for every new model \citep{adamczewski2026fme}. GPT-6 Astra's tactile policy was guided by 40 expert demonstrations per task \citep{wang2026tactile}. None of this belongs to one model, so the next model can use it as it is: it is the portable work of Figure~\ref{fig:concept}. The trained robot policies are the opposite case. Their value sits in their weights, and the general models that passed them did not use those weights. That is tied work.

\emph{The catch-up is uneven.} With dexterous robot hands, GPT-6 Astra succeeded in 19\% of attempts, against 37--61\% for most trained policies \citep{zhou2026gpt6robot}. On touch, $N_0$-TWAM's sibling $N_0$-VTLA stayed ahead of it, 96.2\% to 93.8\% \citep{wang2026tactile}. On robot tasks with several steps, no autonomous system completed more than about 37\% \citep{arkhangelskiy2026phail}. General models also differ from one another: Claude Fable 5.2 solved 3\% of the Erd\H{o}s problems, and on real arms it stayed below the best trained policy. What matters to a team is how fast AI improves at the team's own kind of work.

These are stories, chosen because they are striking, and some of the numbers come from the models' own developers. They leave two questions for the data: how fast do AI tools improve (Section~\ref{sec:growth}), and when is a project small enough to start (Section~\ref{sec:backtest})?

\section{How Fast Do AI Tools Improve?}
\label{sec:growth}
\label{sec:data}

To plan a sleep, a team needs to know how fast its project shrinks while it waits. No public dataset measures this directly, so we use three stand-ins: the price of a fixed capability, the length of task that AI completes, and the share of real software issues that AI leaves unsolved (Figure~\ref{fig:growth}, Table~\ref{tab:growth}; sources in Appendix Table~\ref{tab:inventory}). We read a price cut by half as a job that takes half as long. This fits best a team limited by its AI budget, since the same money then buys twice the work each month; for other teams it is an approximation.

\paragraph{The price of a fixed capability.} A given level of skill gets cheaper each time a cheaper model reaches it. GPT-4's score on the MMLU knowledge test, for example, cost \$37.50 per million tokens when GPT-4 launched in March 2023 and \$0.18 with Gemini 2.0 Flash in February 2025, 208 times less \citep{epochprices}. We collect 34 such histories with 119 price drops: 14 from Epoch AI, 12 from the cost of a full run on the Aider coding leaderboards \citep{aider2025}, and 8 from the cost of a full run of mini-SWE-agent, a 100-line agent that can run any model, on SWE-bench Verified \citep{jimenez2024,minisweagent2025}. We follow each history until its source ends, between December 2024 and February 2026. Over all 34, the price halves every 2.5 months (95\% interval 2.2--2.8): a job that costs \$100 today costs about \$3.50 a year later. Epoch AI's own 2026 study, based on the cost of a run, finds a slower fall: 47\% a quarter, or half every 3.3 months. The fall is fastest while a capability is new (66\% a quarter) and slows to 32\% a quarter two years later \citep{emberson2026plunging}.

\begin{figure*}[t]
\centering
\includegraphics[width=\textwidth]{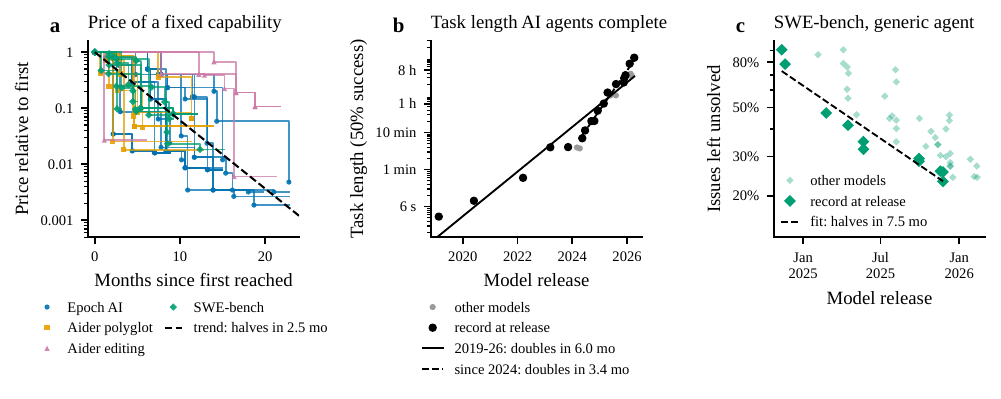}
\vspace{-14pt}
\caption{\textbf{How fast AI tools improve.} (a) Price of a fixed capability, relative to its first price, for 34 histories from four sources, each followed to the end of its data; dashed: long-run trend. (b) Length of task that models complete half the time (METR, 26 models); black: models that set a record at release; lines: fits to records for 2019--2026 and since 2024. (c) Share of SWE-bench Verified issues that the generic agent (mini-SWE-agent) leaves unsolved, by model release date; dark: records.}
\label{fig:growth}
\vspace{-6pt}
\end{figure*}

\begin{table}[t]
\centering
\footnotesize
\caption{\textbf{Growth rates of AI tools.} $n$: price histories, or models that set a record. $g$ and $g_J$: smooth and stepwise rate per month. Parentheses: 95\% bootstrap intervals; for prices they redraw whole benchmarks, because histories from one benchmark share models.}
\label{tab:growth}
\setlength{\tabcolsep}{5pt}
\begin{tabular}{@{}lrlrrrl@{}}
\toprule
 & & & Months to & Months & Price & \\
Measure & $n$ & $g$ & halve or double & between drops & kept & $g_J$\\
\midrule
Price, all histories & 34 & 0.28 (0.24--0.31) & 2.5 & 3.8 & 47\% & 0.14 (0.12--0.16)\\
\quad Epoch AI & 14 & 0.31 & 2.2 & 3.7 & 44\% & 0.15\\
\quad Aider polyglot & 8 & 0.28 & 2.4 & 4.9 & 39\% & 0.12\\
\quad Aider editing & 4 & 0.19 & 3.7 & 6.4 & 45\% & 0.09\\
\quad SWE-bench & 8 & 0.27 & 2.5 & 2.5 & 59\% & 0.16\\
Task length (METR), since 2024 & 13 & 0.20 (0.19--0.22) & 3.4 & -- & -- & --\\
Task length (METR), 2019--2026 & 18 & 0.12 (0.10--0.17) & 6.0 & -- & -- & --\\
Unsolved issues (SWE-bench) & 11 & 0.09 (0.06--0.11) & 7.5 & -- & -- & --\\
\bottomrule
\end{tabular}
\vspace{-8pt}
\end{table}

\paragraph{Prices fall in steps.} Prices do not slide; they drop when a cheaper model ships. In our histories a drop comes every 3.8 months on average (3.1--4.8) and leaves 47\% of the old price. A team that waits one more month sees 0.26 drops on average, each cutting 53\%, so it can expect to save about 14\%. We call this the \emph{stepwise rate}, $g_J=0.14$ per month (0.12--0.16). It is lower than the \emph{smooth rate} of the long-run trend, $g=0.28$, because it averages over all possible futures, including the unlucky ones in which no cheaper model ships for a long time. Since models do arrive in steps, the stepwise rate is the one to plan with.

\paragraph{Is the pace speeding up?} One average pace could mislead if AI improves faster and faster. By one count, Anthropic shipped a frontier model every 46 days in the first half of 2026 and every 26 days from July to late September, although the time between genuinely new flagship models hardly changed \citep{sullivan2026nonstop}. A price history counts a release only if it makes a given skill cheaper. To follow prices past February 2026, we replace Epoch AI's token prices with the cost per task from its 2026 study \citep{emberson2026plunging}, which gives 43 histories up to July 2026 (Table~\ref{tab:pace}; Appendix~\ref{app:paths}). A price drop came every 3.2 months in 2024, 4.4 in 2025 and 3.7 in 2026, and cut the price by half or a little more. For skills of the same age, the pace changed by $-3$\% a year (95\% interval $-29$ to $+46$\%). So we see no speed-up, but we cannot rule one out. METR's update also reports no obvious acceleration \citep{metr2026q4}. Since 2024 the stepwise rate is 0.13, close to the 0.14 of our 34 histories, which we use in the rest of the paper.

\begin{table}[t]
\centering
\footnotesize
\caption{\textbf{The pace of price drops by period}, in 43 price histories on 11 benchmarks up to July 2026. The last column is $1/g_J$: the project size, in months, above which a team should sleep if the work is tied and only the finish date matters (Section~\ref{sec:backtest}). Parentheses: 95\% intervals from redrawing whole benchmarks.}
\label{tab:pace}
\setlength{\tabcolsep}{5pt}
\begin{tabular}{@{}lrrrll@{}}
\toprule
 & Price & Months & Price & & Sleep if longer\\
Period & drops & between drops & cut & $g_J$ & than (months)\\
\midrule
2024 & 35 & 3.2 & 58\% & 0.18 (0.14--0.23) & 5.5 (4.4--7.1)\\
2025 & 66 & 4.4 & 50\% & 0.11 (0.09--0.14) & 8.8 (7.4--11.0)\\
January--July 2026 & 34 & 3.7 & 51\% & 0.14 (0.08--0.20) & 7.3 (4.9--12.7)\\
\addlinespace
2025 and 2026 & 100 & 4.1 & 50\% & 0.12 (0.10--0.15) & 8.3 (6.8--10.0)\\
All since 2024 & 135 & 3.9 & 52\% & 0.13 (0.12--0.15) & 7.5 (6.6--8.1)\\
\bottomrule
\end{tabular}
\vspace{-8pt}
\end{table}

\paragraph{What AI can do.} METR's time horizon is the length of task, in hours of a human expert's time, that a model completes half the time \citep{kwa2025,metrdata}; we use 26 models from 2019 to April 2026. Among models that set a record at release, it has doubled every 3.4 months since 2024. METR's own update in November 2026, with new tasks and newer models, finds 3.6 months (95\% interval 2.1--4.9) \citep{metr2026q4}. On SWE-bench Verified, the share of real GitHub issues that mini-SWE-agent leaves unsolved halves every 7.5 months.

\paragraph{What this means for a sleeper.} All three measures move in months, not years, but they do not agree on one pace, and neither did the stories of Section~\ref{sec:stories}. The slower AI improves at a team's own kind of work, the larger the projects it should start right away. The playbook in Section~\ref{sec:sleep} therefore shows all three measures side by side.

\section{When Does Waiting Pay?}
\label{sec:backtest}

We first turn the question into one comparison. We then work it out for AI that improves a little every day (Theorem~\ref{thm:solo}) and for AI that improves in releases (Theorem~\ref{thm:jump}), and test the answer on past prices.

\paragraph{Three numbers.} The first is the \emph{size} $W$ of the project: how many months it would take with today's tools. The second is its \emph{lock-in} $\theta$: how much the work stays tied to the tools it starts with. Work stored in model weights or run on fixed hardware has $\theta=1$, since it gains nothing from later models once started. Work that moves to each new model at no cost has $\theta=0$. Much work lies in between, and work that teaches the team as it goes has $\theta<0$. The third is the \emph{effort cost} $\kappa$: how many months of delay a month of work is worth. If only the finish date matters, $\kappa=0$; if a month of work is as bad as finishing a month later, $\kappa=1$. Any $\kappa\ge0$ is possible; our examples use 0, 0.5 and 1.

\paragraph{One comparison.} A team that has not started can always wait one more month. That costs a month of delay. In return, better tools shrink the job. Let $G$ be the months of work that this extra month of waiting saves on average. Each of them is worth $1+\kappa$ months, because the team finishes a month earlier and spends a month less effort. This gives the rule.

\begin{defbox}[The wake-up rule]
Keep sleeping as long as one more month of waiting saves more than it costs:
\begin{equation}\label{eq:compare}
\underbrace{(1+\kappa)\,G}_{\text{value of the work saved}\vphantom{pg}}\;>\;\underbrace{\vphantom{(1+\kappa)\,G}\;1\;}_{\text{the month spent waiting}\vphantom{f}}
\end{equation}
Otherwise, start. A big job saves more by waiting than a small one, so the rule comes down to a size: start once better tools have shrunk the job to the wake-up size $W^*$ (Theorems~\ref{thm:solo} and~\ref{thm:jump}).
\end{defbox}

Take the 12-month job of Figure~\ref{fig:concept}, with AI improving as in Section~\ref{sec:growth}. If the job is tied, a month of waiting saves 1.7 months of work on average, so the team should sleep, even if only the finish date matters. Once the job is down to 7.2 months, another month of waiting saves just one month of work, and the team should start. If the job is portable, a month of waiting saves only 0.7 months, because the team would get most of the gain anyway by moving to new models as it works. It should start now if only the finish date matters. If effort is as costly as delay, saving half a month is enough, and it should sleep until the job is down to 5.7 months.

\paragraph{The model.} We begin with smooth progress at a rate $g$. Time $t\ge0$ is in months.

\begin{assumption}[Tools]\label{ass:tools}
Frontier tool productivity is $A(t)=e^{gt}$, $g>0$; the doubling time is $\tau=\ln2/g$.
\end{assumption}

\begin{assumption}[Project and lock-in]\label{ass:project}
A project needs $W>0$ units of work, one unit being a month with time-0 tools. A team that starts at $s\ge0$ produces at rate $q(t;s)=\exp(g[t-\theta(t-s)])$ for $t\ge s$, with lock-in $\theta\le1$, and finishes at $T(s)=\inf\{T:\int_s^Tq(t;s)\,dt\ge W\}$.
\end{assumption}

\begin{assumption}[Objective]\label{ass:cost}
Starting at $s$ costs $C(s)=T(s)+\kappa\,(T(s)-s)$ months of delay, where the effort cost $\kappa\ge0$ prices a month of work relative to a month of delay.
\end{assumption}

With $\theta=1$ a team keeps its start-date tools; with $\theta=0$ it moves to each new tool and keeps its progress. By time $s$, a waiting project has shrunk to $w(s)=We^{-gs}$ months of work with the tools of the day.

\begin{theorem}[Big Sleep Theorem]\label{thm:solo}
Under Assumptions~\ref{ass:tools}--\ref{ass:cost}, let $z=gW(\theta+\kappa)$. If $z\le1$, $C$ is strictly increasing and the optimal start is $\sk=0$. If $z>1$, $C$ is strictly convex with unique minimizer
\begin{equation}\label{eq:rule}
\sk=\tfrac1g\ln\big(gW(\theta+\kappa)\big),
\end{equation}
at which the project has shrunk to $w(\sk)=W^*=1/(g(\theta+\kappa))$. The run length $R^*=T(\sk)-\sk$ does not depend on $W$: it is $\ln\!\big(\tfrac{1+\kappa}{\theta+\kappa}\big)\big/\big(g(1-\theta)\big)$ if $\theta<1$ and $1/(g(1+\kappa))$ if $\theta=1$.
\end{theorem}

\begin{figure}[t]
\centering
\includegraphics{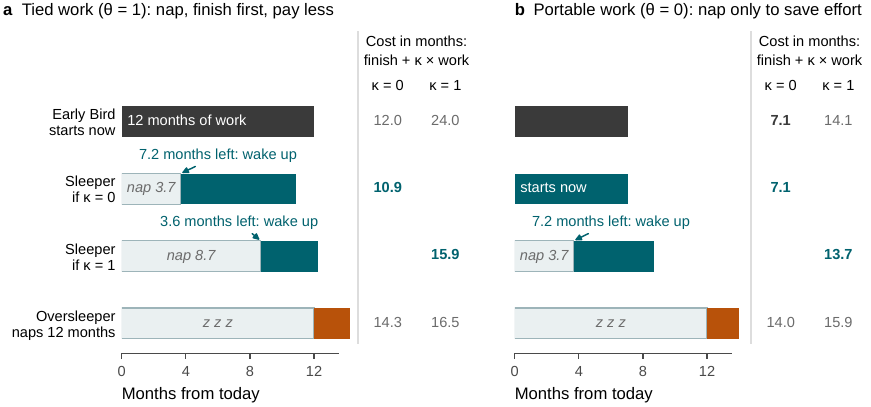}%
\caption{\textbf{When to wake up if AI improves smoothly.} The job, teams and costs of Figure~\ref{fig:concept}, with AI improving a little every day at $g=0.14$ per month, as in Theorem~\ref{thm:solo}. The Sleeper wakes once the job has shrunk to $W^*$, which is $7.2$ months of work for $\theta+\kappa=1$ and $3.6$ for $\theta+\kappa=2$, so each effort cost has its own row; with $\theta=\kappa=0$ it starts now. Bold marks the lowest cost.}
\label{fig:smooth}
\end{figure}

The theorem is rule~\eqref{eq:compare} worked out. While a team waits, a job of $w$ months shrinks by $gw$ months per month. A tied job saves all of that, so $G=gw$. If the work is partly portable, the team would gain some of it anyway while working, and waiting saves only $G=gw/(1+g(1-\theta)w)$. Setting $(1+\kappa)\,G=1$ gives the size
\begin{equation}\label{eq:wstar}
W^*=\frac{1}{g\,(\theta+\kappa)}\,.
\end{equation}
The sleep ends at a size, not a date, and once the team wakes, how long it works does not depend on how big the project was. Figure~\ref{fig:smooth} applies the theorem to the 12-month job of Figure~\ref{fig:concept}. If the job is tied, the Sleeper naps 3.7 months when effort is free and 8.7 months when a month of work costs as much as a month of delay; if it is portable, the Sleeper starts now in the first case and naps 3.7 months in the second. With $\theta=1$, $\kappa=0$ and an 18-month doubling time, $W^*=\tau/\ln2\approx26$ months, the 26-month rule of \citet{gottbrath1999}. With $\theta+\kappa\le0$, as when doing the work teaches the team enough, a team should never wait (Corollary~\ref{cor:when}). Faster progress does not always mean a longer sleep: the wait $\sk$ grows with $g$ only while $z<e$ and shrinks after (Proposition~\ref{prop:cs}).

\paragraph{When AI improves in releases.} Theorem~\ref{thm:solo} lets AI improve a little every day. Real progress comes in steps, when new models ship, and a team does not know when the next one will come. The comparison stays the same; only $G$ changes. Replace Assumption~\ref{ass:tools} by the following.

\begin{assumption}[Releases]\label{ass:releases}
New models ship at random times, at rate $\lambda$ per month (a Poisson process). Each release multiplies tool productivity by a factor $J>1$, drawn independently from one distribution, so a job that has not started keeps a share $1/J$ of its work. $A(t)$ is the product of the factors of all releases up to $t$. A team that starts at $s$ works at rate $q(t;s)=A(s)^{\theta}A(t)^{1-\theta}$ with $0\le\theta\le1$: at rate $A(s)$ if its work is fully tied and $A(t)$ if it is fully portable. Teams see past releases but not future ones.
\end{assumption}

\Needspace{13\baselineskip}%
\begin{theorem}[Big Sleep Theorem for releases]\label{thm:jump}
Under Assumptions~\ref{ass:project}--\ref{ass:releases}, let $V(w)$ be the expected run time of a job of $w$ months that starts now, and let
\begin{equation}\label{eq:G}
G(w)=\lambda\,\big(V(w)-\E[V(w/J)]\big)
\end{equation}
be the run time that one more month of waiting saves on average. Suppose $(1+\kappa)\,G(w)\le1$ holds exactly for the jobs of at most some size $W_J^*$. Then the expected cost is lowest if the team starts at the first moment, now or at a release, when the work left is at most $W_J^*$.
\begin{enumerate}[label=(\alph*),nosep,leftmargin=*]
\item \emph{Tied work} ($\theta=1$): this holds, since $G(w)=g_Jw$ with $g_J=\lambda(1-\E[1/J])$. So $W_J^*=1/(g_J(1+\kappa))$.
\item \emph{Portable work} ($\theta=0$): this holds, since $G$ increases from $0$ toward $1$ but never reaches it. If $\kappa=0$, start now. If $\kappa>0$, then $1/(g_J(1+\kappa))\le W_J^*\le1/(g_J\kappa)$.
\end{enumerate}
\end{theorem}

\emph{In our data}, a release comes every 3.8 months on average and saves 53\% of the job. For tied work, a month of waiting therefore saves $g_J=14\%$ of the job on average. That is one month of work for a job of 7.2 months, the size for $\kappa=0$, and half a month for a job of 3.6 months, the size for $\kappa=1$. For portable work, a month of waiting always saves less than a month of work, however big the job, so with free effort sleeping never pays; with $\kappa=1$ the size is 5.7 months. For work in between, the condition of the theorem holds at every lock-in we tried on our data; at $\theta=0.5$ the sizes are 13.9 and 4.7 months. It also held for every other pattern of releases we tried, even rare and huge ones (Appendix~\ref{app:verify}), but we have no proof that it always does.

\emph{Which theorem to use.} The two have separate proofs and agree when releases are small and frequent. Releases end the sleep at a larger job than smooth progress of the same average speed, because $g_J\le\lambda\,\E[\ln J]$: a sleeper may be unlucky and wait a long time for the next model. We use Theorem~\ref{thm:jump} where we see each release, as in price histories. We use Theorem~\ref{thm:solo} where we know only a trend, as for METR's task lengths, and for races (Section~\ref{sec:race}).

\emph{If the pace itself changes.} Both theorems take the average pace of AI as steady. If it speeds up or slows down, the smooth rule stays the same with the pace of the day: start a tied job once it is down to $1/((1+\kappa)\,g(t))$ months, where $g(t)$ is the pace at that time (Proposition~\ref{prop:pace}). This holds as long as the pace grows more slowly than AI itself improves; at 14\% a month, the pace could still grow about fivefold in a year. So a team does not need to forecast the pace. It needs to measure it again while it waits. With releases, a pace that keeps rising makes the right size a little smaller, because waiting will pay more later than it does today. If price drops became twice as frequent every year for the next three years, the size for tied work with free effort would be 6.0 months today instead of 7.2.

Figure~\ref{fig:concept} draws one future with releases. We simulate 100{,}000 futures with the release rate and the 119 price drops of Section~\ref{sec:growth}. In 47\% of them a single release takes the job past all three sizes in the caption at once; the figure shows the one of these that is closest to the medians of all futures. Its first release, at month 4.4, cuts the job from 12 months to 3.5, so the Sleeper wakes at the same moment in every case. Portable work with $\kappa=0$ should start now, as the Early Bird does; the Sleeper in Figure~\ref{fig:concept}b follows $\kappa=1$. Proofs are in Appendix~\ref{app:proofs}.

\begin{figure}[t]
\centering
\includegraphics{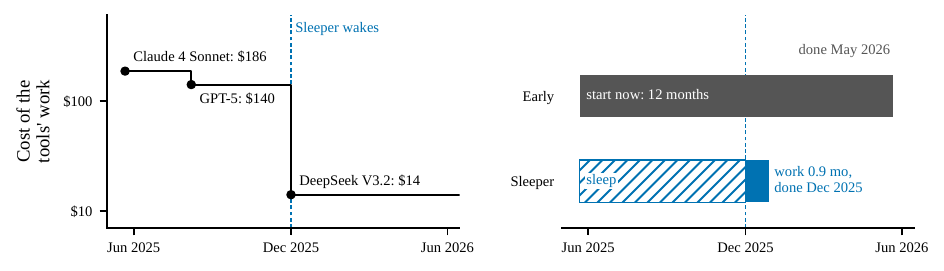}%
\caption{\textbf{A worked example on real prices.} Left: cost of one full SWE-bench Verified run with the cheapest model that resolves at least 60\% of issues. Right: a 12-month job tied to the model it starts with. The early team starts in May 2025; the sleeper follows Theorem~\ref{thm:jump} and wakes in December (dashed line in both panels).}
\label{fig:replay}
\vspace{-8pt}
\end{figure}

\paragraph{A worked example.} Suppose that in May 2025 a team faces a job that would take 12 months with the cheapest model able to resolve 60\% of SWE-bench Verified, and that the job is tied to the model it starts with, for instance because the team fine-tunes it. The model's price is a real history (Figure~\ref{fig:replay}): one full run cost \$186 with Claude 4 Sonnet in May 2025, \$140 with GPT-5 in August and \$14 with DeepSeek V3.2 in December. With $g_J$ fitted on the other data sources, the job is small enough at 7.5 months. In May it is 12 months: sleep. In August it is 9.1 months: keep sleeping. In December it is 0.9 months: wake up. The sleeper finishes at the end of December 2025, almost five months before a team that started in May, after one-thirteenth of the work. No start date would have done better on this history. Across all 34 histories, the rule cut the finish time of a 12-month tied job by a median of 37\%.

\paragraph{The test.} We repeat the example on all 34 price histories, for 11 project sizes from two weeks to three years, three levels of lock-in ($\theta=0$, 0.5 and 1) and three effort costs ($\kappa=0$, 0.5 and 1). When the price halves before the team starts, the job takes half as long; after the start, only the portable part of the work still speeds up. We compare four rules with starting now:
\begin{itemize}[nosep,leftmargin=*]
\item \emph{Always wait} for the next cheaper model: the Big Sleep Theory taken literally.
\item \emph{Fixed date}: sleep until the date $\sk$ of Theorem~\ref{thm:solo}, chosen on day one.
\item \emph{Smooth rule}: start at the size in Theorem~\ref{thm:solo}, with the long-run trend $g$.
\item \emph{Release rule}: start at the size in Theorem~\ref{thm:jump}, with the observed price drops.
\end{itemize}
The rates come from the other sources only, never from the history being tested. We score a rule by how much of the best possible saving it captures, where the best start is chosen in hindsight. Prices are held flat after the last observation, which favors starting now. Appendix Tables~\ref{tab:backtest} and~\ref{tab:backtestsize} give every number.

\begin{figure*}[t]
\centering
\includegraphics[width=0.97\textwidth]{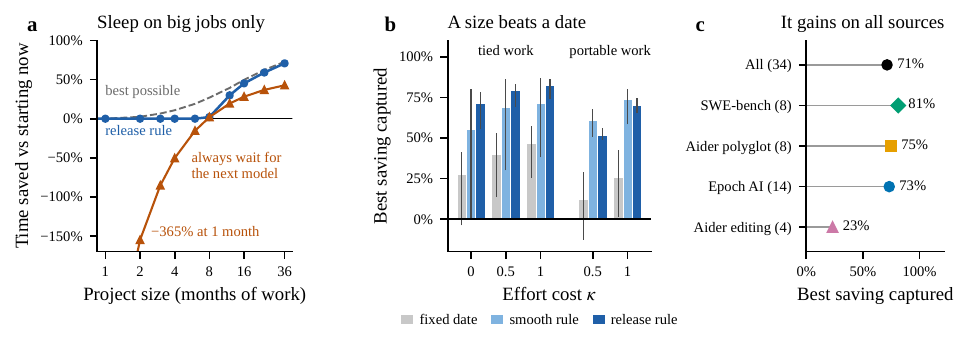}
\vspace{-12pt}
\caption{\textbf{The rules tested on 34 price histories.} (a) Average change in the finish date against starting now, for tied work when only the finish date matters. (b) Share of the best possible saving that each rule captures; thin lines: 95\% intervals from redrawing whole benchmarks. (c) The release rule by data source, for tied work with $\kappa=0$; number of histories in parentheses.}
\label{fig:backtest}
\vspace{-6pt}
\end{figure*}

\paragraph{Always waiting is wrong for small jobs.} Take tied work when only the finish date matters (Figure~\ref{fig:backtest}a). On average, a team that always waits for the next model takes 4.6 times as long to finish a one-month project and 50\% longer to finish a four-month one. It breaks even at about eight months and finishes a 12-month project 19\% sooner. The release rule starts every project of up to six months at once. It finishes a 12-month project 30\% sooner (best possible: 39\%) and a three-year one 71\% sooner (73\%).

\paragraph{A size beats a date.} For tied work the release rule captures 71--82\% of the best possible saving, while the fixed date captures 27--47\%, because it ignores what has shipped: it may sleep on after a big release, or wake just before one (Figure~\ref{fig:backtest}b). The release rule is at least as good as starting now in 92\% of cases. When only the finish date matters, the other 8\% are projects of 8 to 16 months for which the next cheaper model came too late; there the team finished a median of 20\% later. The rule gains on all four sources (Figure~\ref{fig:backtest}c), but only 23\% on Aider's code-editing histories, whose prices fell more slowly than the other sources predicted.

\paragraph{Where the evidence is weaker.} For portable work with costly effort, the release rule captures 52--70\% and the smooth rule 61--73\%. The smooth rule sleeps longer, and on these histories that paid. For tied work the same habit makes it unreliable: with free effort it captures 55\%, with a 95\% interval from 0 to 80\%, against 56 to 78\% for the release rule. The rates also use some prices from after the start of the history being tested. If a team knows only the prices seen by each date, the release rule captures 74--84\% for tied work on the 21 histories that begin once ten price drops had been seen elsewhere, against 77--86\% with all the data.

\section{How Fast Does Specialized Work Go Stale?}
\label{sec:shelf}

The theorems tell a team when to wake up once it knows its lock-in $\theta$. This section measures, on public coding benchmarks, how long specialized work stays ahead of general AI and how much of it moves to the next model.

\begin{figure*}[t]
\centering
\includegraphics[width=\textwidth]{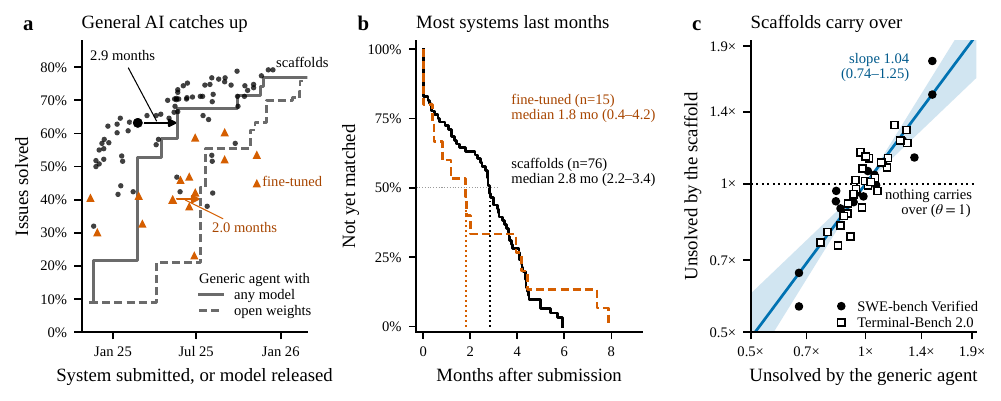}
\vspace{-14pt}
\caption{\textbf{Specialized work on SWE-bench goes stale in months, but scaffolds move to new models.} (a) Specialized systems (dots, triangles) and the best score of the generic agent so far (lines). Arrows: two shelf lives. (b) Share of systems not yet matched by the generic agent, with any model for scaffolds and with an open-weight model for fine-tuned systems; medians with 95\% intervals. (c) Share of tasks left unsolved by a scaffold and by the generic agent with the same model, each relative to that scaffold's average over models. On the diagonal, a better model helps both equally ($\theta=0$).}
\label{fig:shelf}
\vspace{-6pt}
\end{figure*}

\paragraph{The measure.} SWE-bench Verified asks a system to fix 500 real GitHub issues. We call mini-SWE-agent, a small agent that the benchmark's authors run with many models, the \emph{generic agent}, and every other submission a \emph{specialized system}. Most are \emph{scaffolds}, the prompts, tools and workflows that a team builds around a vendor's model; the rest are \emph{fine-tuned} models with weights of their own. A system's \emph{shelf life} runs from its submission to the release of the first model that solves at least as many issues inside the generic agent. For example, Anthropic's scaffold for Claude 3.7 Sonnet solved 63\% of the issues in February 2025, and in May Claude 4 Sonnet solved 65\% inside the generic agent: a shelf life of 2.9 months (black arrow in Figure~\ref{fig:shelf}a). We count the 91 systems submitted since November 2024, when the first model run with the generic agent came out: 76 scaffolds from 52 teams and 15 fine-tuned systems from 12.

\paragraph{Specialized systems last two to four months.} The median scaffold was matched after 2.8 months (95\% interval 2.2--3.4; Figure~\ref{fig:shelf}b). One in six was matched already on the day it was submitted, and four were still ahead when our data end in February 2026, which the Kaplan--Meier estimate allows for \citep{kaplan1958}. The median fine-tuned system was matched by an open-weight model after 1.8 months (0.4--4.2); if closed models count too, 13 of the 15 were matched on the day they came out. The medians are 3.8 and 3.9 months for all 133 systems since 2023, and stay between 1.8 and 3.8 if a match takes two points more, or if only the generic agent's earlier versions count. Leaderboard records are briefer still: half are beaten within 11 days.

\paragraph{A scaffold buys a head start.} With the same model, the median scaffold solves 19\% (14--25\%) of the issues that the generic agent leaves unsolved. Better models alone bring the generic agent as far in 2.3 months, at the pace of Section~\ref{sec:growth}, so a short shelf life is to be expected. Building a scaffold may still have paid off: we do not know how long it took. Part of the gain may be tuning to the benchmark, as it mostly vanishes when others run the agents. On Terminal-Bench 2.0, the median edge of five agents over mini-SWE-agent is about zero \citep{merrill2026}; METR finds that neither Claude Code nor Codex beats its default scaffolds \citep{metr2026scaffolds}; and across seven models no agent leads consistently \citep{liu2026harness}.

\paragraph{Scaffolds move to new models, weights do not.} Lock-in $\theta$ is the share of later progress that does not reach work already started, and for scaffolds we can measure it. If everything carries over, a model that halves the generic agent's failures halves the scaffold's failures too. If nothing carries over, the scaffold's failures stay where they are. We compare the same scaffold across models: seven scaffolds on SWE-bench Verified (17 runs) and five agents that the authors of Terminal-Bench 2.0 ran themselves (29 runs). In both, a model that cuts the generic agent's failures by 10\% also cuts the scaffold's by about 10\% (Figure~\ref{fig:shelf}c; slope 1.04, interval 0.74--1.25). Our best estimate of a scaffold's lock-in is therefore zero, and the data allow at most about a quarter; the playbook uses the cautious $\theta=0.25$. In two published coding tests, scaffolds tuned to one model and moved unchanged to other model families still added 3 to 10 points, although rebuilding them for the new model usually does better \citep{liu2026transfer}. Fine-tuned weights cannot move at all: a better base model means training again, so $\theta=1$, and only the data and the training recipe carry over.

\paragraph{How far to trust this.} The generic agent dates from July 2025, so earlier matches show what was possible, not what anyone had done. Models never run with it cannot count as a match, which makes shelf lives look too long. Frontier models have seen SWE-bench issues in training, and OpenAI found flaws in 59\% of the 138 hard ones it audited \citep{openai2026swebench}, which may make new models look too good and shelf lives too short. Teams also choose which runs to submit. Outside coding we have only examples, picked because they show the effect: in the 13 cases of Appendix Table~\ref{tab:cases}, from Codex in 2021 to robot policies in 2026, general AI overtook a purpose-built system, after a median of six months.

\begin{table*}[t]
\centering
\footnotesize
\caption{\textbf{When to sleep: a playbook.} Wake-up size in months of work with today's tools: start now if the project is smaller, otherwise wait until progress has shrunk it to this size. Price: Theorem~\ref{thm:jump} with the observed price drops. METR task length since 2024 ($g=0.20$) and SWE-bench unsolved share ($g=0.09$): Theorem~\ref{thm:solo}. Lock-in of scaffolds: the cautious value from Section~\ref{sec:shelf}. Last column: what the price measure says for a 12-month project with free effort.}
\label{tab:sleep}
\setlength{\tabcolsep}{3pt}
\begin{tabularx}{\textwidth}{@{}>{\raggedright\arraybackslash}X r rr rr rr >{\raggedright\arraybackslash}p{3.3cm}@{}}
\toprule
& & \multicolumn{2}{c}{Price} & \multicolumn{2}{c}{METR length} & \multicolumn{2}{c}{SWE-bench} & \\
\cmidrule(lr){3-4}\cmidrule(lr){5-6}\cmidrule(lr){7-8}
Kind of work & $\theta$ & $\kappa=0$ & $\kappa=1$ & $\kappa=0$ & $\kappa=1$ & $\kappa=0$ & $\kappa=1$ & A 12-month project\\
\midrule
\textbf{Stored in weights or tied to hardware}: fine-tuning a domain model, training a robot policy, a pretraining run & 1 & 7.2 & 3.6 & 4.9 & 2.4 & 10.8 & 5.4 & sleep for one or two price drops ($\approx$4 months); collect data meanwhile\\
\textbf{Agent scaffold or harness}: prompts, tools and workflows around a vendor model & $\le 0.25$ & 23.3 & 5.2 & 19.5 & 3.9 & 43.3 & 8.7 & start now; move the scaffold to each new model\\
\textbf{Half tied}: a product with a fine-tuned component inside a portable pipeline & 0.5 & 13.9 & 4.7 & 9.8 & 3.3 & 21.7 & 7.2 & close to the line: start now, or at the next release\\
\textbf{Data, evaluations, skills}: a benchmark, a labeled dataset, the team's know-how & $\le 0$ & start now & 5.7 & start now & 4.9 & start now & 10.8 & start now\\
\bottomrule
\end{tabularx}
\vspace{-6pt}
\end{table*}

\section{When to Sleep}
\label{sec:sleep}

\subsection{A playbook for teams working alone}

Table~\ref{tab:sleep} turns the theorems into advice. To use it, a team answers three questions.
\begin{enumerate}[nosep,leftmargin=*]
\item \emph{How long would the project take with today's tools?} Call it $W$, in months.
\item \emph{Is the work tied to the model it starts on?} Trained weights are ($\theta=1$). Data, tests and checked proofs are not ($\theta=0$). Scaffolds are at most a quarter tied (Section~\ref{sec:shelf}).
\item \emph{Is effort costly?} If only the finish date matters, $\kappa=0$. If a month of the team's work costs as much as a month of delay, $\kappa=1$.
\end{enumerate}
The table then gives a size. If $W$ is smaller, start now. If it is larger, sleep, ask the first question again after each big release, and start once the answer is below the size. Work stored in weights or tied to fixed hardware should wait if it would take more than about seven months (five on METR's faster measure, eleven on SWE-bench's slower one), or half of that if effort is as costly as delay. Scaffolds, data, evaluations and skills should start now, unless effort is costly. The size need not be exact: for a tied 12-month job, waking at a size a quarter too large or too small delays the finish by less than a week on average, and even half or one and a half times the right size costs less than a month.

Four hypothetical teams, each planning a job of 12 months with today's tools, show how to read the table.

\paragraph{A robotics start-up} plans to train its own robot policy. The policy lives in its weights ($\theta=1$) and only the launch date matters ($\kappa=0$). Twelve months is more than the size on all three measures (7.2, 4.9 and 10.8), so the team should sleep. At the pace of past price drops, the job gets small enough after a median of about four months, usually at the first drop, and the team finishes after nine months on average instead of twelve. The sleep is not idle: robot data, demonstrations and test tasks carry over to whatever model comes next, as the tactile demonstrations did for GPT-6 Astra (Section~\ref{sec:stories}), so the team prepares them first. It also sets a deadline. At the past pace, nine months without a single price drop would happen only about one time in ten, so after such a silence progress has probably slowed, and the team should start.

\paragraph{A software company} plans a coding agent on vendor models. Its scaffold is portable (even with the cautious $\theta=0.25$ it should start at any size up to 23 months), so it should start now. It should also move the scaffold to each new model: on SWE-bench, the median scaffold was matched within three months of its submission.

\paragraph{A research group} plans a benchmark of hard problems. A good test gains users as models improve, until models saturate it: FrontierMath Tier 4, a set of research-level problems, now stands at 100\% for the newest models \citep{epoch2026gpt63}, while the 68 Erd\H{o}s problems, all open when the test was built, still tell models apart: the best has settled 37\% of them \citep{epoch2026ada}. The group should start now and make the problems hard enough to last.

\paragraph{A doctoral student} must move a large scientific program to a new language. The new code works with any later model, so the work is portable ($\theta=0$), but each month spent on it is a month taken from research ($\kappa=1$). Twelve months is more than 5.7, so the student should do research first and wait, for a median of about five months. Compared with starting now, the student finishes about two months later on average (month 8.5 instead of 6.4) but works only 2.2 months on the job instead of 6.4.

\subsection{Why racing teams sleep less}
\label{sec:race}

A team that sleeps takes one more risk: someone else may finish first. At the end of August 2026, Julia Stadlmann, who had worked intensively on the gaps between prime numbers for about two years, posted a proof that lowered a record bound from 246 to 240. Within about three days, two teams using AI had lowered it to 212 and then 186 \citep{mackenzie2026}. In 2024 Wouter van Doorn, who is not a professional mathematician, took six months off work to do mathematics, partly because he saw how fast AI was improving: ``If I want to finish these projects, and I want them to be mine, now is the time'' \citep{kakaes2026}.

Suppose two identical labs race to be first to the same result, and being first is worth $P$ months of delay. Each lab picks a start time in secret, possibly at random, and lab $i$ earns
\begin{equation}\label{eq:race}
u_i=P\Big[\mathbf 1\{T(s_i)<T(s_j)\}+\tfrac12\mathbf 1\{T(s_i)=T(s_j)\}\Big]-C(s_i).
\end{equation}
Why can they not both sleep until $\sk$, the best start for a lab alone? If they did, either lab could win for sure by waking slightly earlier, at almost no cost. The other lab would then wake earlier still, and so on, until the rush costs as much as the prize is worth. There is a limit. Let $\so$ be the start with the earliest finish (Theorem~\ref{thm:solo} with $\kappa=0$), so $\so\le\sk$. A lab that starts before $\so$ works with tools so weak that it finishes later. Starting at $s\in[\so,\sk]$ instead of sleeping until $\sk$ costs a \emph{rush} $x(s)=C(s)-C(\sk)$, and the \emph{rush budget} $m=C(\so)-C(\sk)$ is the largest rush that still brings the finish forward.

\begin{theorem}[Races wake everyone too early]\label{thm:race}
Let $\kappa>0$ and $\sk>0$. The race~\eqref{eq:race} has a unique symmetric equilibrium \citep{baye1996,che1998}: (a) if $m\ge P$, the rush $x$ is uniform on $[0,P]$; (b) if $P/2\le m<P$, it has density $1/P$ on $[0,2m-P]$ plus an atom $2(1-m/P)$ at $m$, i.e.\ a start at $\so$; (c) if $m<P/2$, both labs start at $\so$. In (a) and (b) each lab's expected rush is $P/2$ and it earns $-C(\sk)$, what it would earn alone with no prize: the prize is used up by rushing. In every case labs start before $\sk$ almost surely.
\end{theorem}

The proof (Appendix~\ref{app:proofs}) shows that the race is an all-pay auction in which each lab's bid is how early it starts on weaker tools (Lemma~\ref{lem:reduction}). Take the 12-month job of Figure~\ref{fig:smooth} with $\kappa=1$. For tied work, a lab alone starts in month 8.7, the earliest finish comes from starting in month 3.7, and the rush budget is 2.2 months. If being first is worth more than 4.4 months of delay, both labs start in month 3.7. If it is worth less than 2.2 months, they start at random times in between, and on average their rushes together cost as much as the prize is worth. For portable work the start moves from month 3.7 to as early as now. With free effort ($\kappa=0$) the cheapest start is already the earliest finish, and a race changes nothing.

\begin{figure}[t]
\centering
\includegraphics{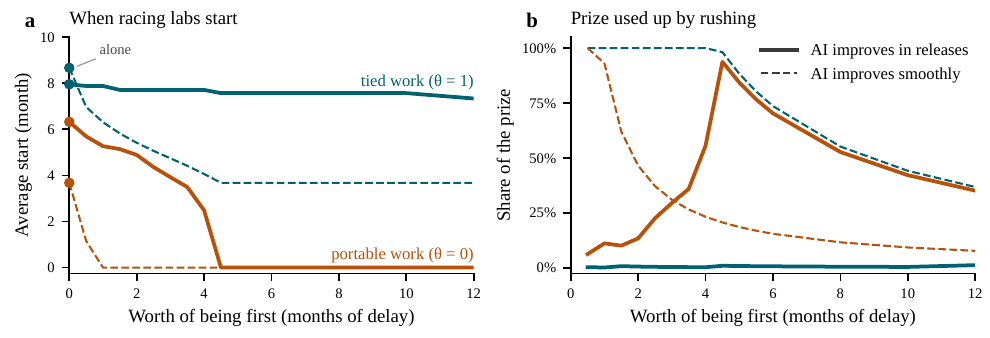}%
\caption{\textbf{With releases, racing labs rush portable work but hardly tied work.} Two labs race with the 12-month job of Figure~\ref{fig:concept} and $\kappa=1$. (a) Average start month; dots show a lab alone. (b) Cost of both labs' rushes, as a share of the prize. Solid: releases at the observed rate, solved numerically. Dashed: Theorem~\ref{thm:race} with $g=0.14$, as in Figure~\ref{fig:smooth}.}
\label{fig:racing}
\end{figure}

\paragraph{With releases, the race matters mostly for portable work.} Theorem~\ref{thm:race} assumes smooth progress, where a lab can always wake a little earlier than its rival. With releases nothing changes between two release dates, so waking earlier means waking a whole release earlier, on weaker tools. We solve this race numerically for the same job and the observed price drops (Figure~\ref{fig:racing}; Appendix~\ref{app:verify}). \emph{Tied work} gains little from a rush: a lab that starts today finishes before one that sleeps until the job is down to 3.6 months in only 29\% of simulated futures. So both labs usually wake at the same release. Even if being first is worth a year of delay, their average start moves only from about month 8 to month 7.3, and the rush uses up about 1\% of the prize. \emph{Portable work} is different, because the lab that starts first always finishes first. A lab alone starts in month 6.3 on average. Racing labs start in month 4.9 if being first is worth two months, and now if it is worth 4.5 months, when the rush uses up 94\% of the prize.

\paragraph{What makes a race better or worse.} Four more results for smooth progress are in Appendix~\ref{app:model}. \emph{Speed}: once AI is so fast that even the earliest finish needs some sleep, still faster progress shrinks the rush budget, and a smaller prize makes both labs rush all the way to $\so$ (Proposition~\ref{prop:budget}; Figure~\ref{fig:race}). \emph{Secrecy} is not the cause: if each lab can see whether the other has started, both still earn what they earn in Theorem~\ref{thm:race}; for a small prize, one lab starts early and the other sleeps until $\sk$ (Theorem~\ref{thm:obs}). \emph{Sharing} softens the race: the loser recovers part of the winner's work through papers, open weights or staff who move (Theorem~\ref{thm:spill}). \emph{Copying} does the opposite harm: if a follower can copy the leader, each waits for the other and both start too late (Theorem~\ref{thm:woa}).

\subsection{Limits of the advice}
\label{sec:alt}
\begin{itemize}[nosep,leftmargin=*]
\item \emph{Someone has to stay awake.} We take the progress of AI as given. That is fair for one team, but the progress that sleepers wait for is made by people who are awake: they train the models, write the tests and collect the data. If everyone slept, there would be nothing to wait for. Our rule is advice for a team, not for a field.
\item \emph{Working teaches.} Teams learn by doing \citep{arrow1962}, and firms must build skills and data around a new technology before it pays off \citep{brynjolfsson2021}. In our terms learning is negative lock-in. It shortens the sleep, and enough of it ends the sleep (Corollary~\ref{cor:when}).
\item \emph{Progress can stall}, as it did on Aider's code-editing histories. This is why a team that sleeps needs a deadline, such as nine months without a price drop.
\item \emph{General AI may not catch up everywhere.} It still trails trained policies on dexterous robot hands (Section~\ref{sec:stories}). The rule waits until the job has actually shrunk, so where that never happens, only the deadline ends the sleep.
\item \emph{The sizes rest on imperfect data.} Leaderboard entries are self-reported, many systems are never submitted, benchmarks can leak into training data, several robotics and science results come from a single run or from the model's own developer, and we chose the stories because they are striking. These biases move the levels of our estimates, but the order of magnitude, months, holds across every source.
\item \emph{The model is simple.} Progress is smooth or comes in independent releases, at a pace that we take as steady except in Proposition~\ref{prop:pace}, lock-in and effort costs are single numbers that a team must estimate, and racing labs are identical.
\end{itemize}

\section{Conclusion}
\label{sec:concl}

The Big Sleep Theory says that AI improves so fast that we may only need to sleep and wait for it. For some work, and for a while, that is right. What AI can already do costs half as much every 2.5 months, so a large project built on today's AI can finish earlier if the team sleeps first.

But the theory does not say when to wake up. The Big Sleep Theorem does, and its answer is a size, not a date: sleep while the job is too big, and start once better AI has shrunk it enough. On 34 price histories this rule captures 71--82\% of the best possible saving for tied work, against 27--47\% for a fixed date. Two questions set the size. \emph{Is the work tied to today's AI?} At the past pace, tied work should wait if it would take more than about seven months. Problem statements, checked proofs, data and most scaffolds carry over to the next model, so they should start now. \emph{Is effort costly?} If a month of work is as bad as a month of delay, the size for tied work is halved, and even portable work should wait if it is large. A race shortens the sleep mostly for portable work, where the team that starts first finishes first.

Three things could change these answers. AI may slow down, so a team that sleeps needs a deadline. We measured lock-in only for coding scaffolds; for robots, laboratories and other fields we have examples, not measurements. And we take the pace of AI as given, although it is set by people who are awake. We release the data and code so that the sizes can be updated as AI improves. Sleeping can be a good plan, as long as the size of the job sets the alarm and not the calendar.

\section*{Acknowledgments and Use of AI}
The authors used an AI assistant (Claude, Anthropic) to help collect and analyze the data, write the analysis code, derive and numerically check the proofs, search the literature and draft the text. The authors reviewed all content and take full responsibility for it.

\setlength{\bibsep}{0.85\bibsep}%

\clearpage
\appendix
\sloppy
\section{Further Results of the Model}
\label{app:model}

This appendix gives the smaller results that the main text uses. Progress is smooth (Assumptions~\ref{ass:tools}--\ref{ass:cost}). A team that starts in month $s$ has $w(s)=We^{-gs}$ months of work left, finishes in month $T(s)$ and pays $C(s)$. The running example is the job of Figure~\ref{fig:smooth}: 12 months of tied work with $\kappa=1$ and $g=0.14$ per month. Proofs are in Appendix~\ref{app:proofs} and numerical checks in Appendix~\ref{app:verify}.

The first result turns the job left at the start into months of work. A team whose work is partly portable keeps getting faster as it works, so it needs fewer than $w$ months.

\begin{lemma}[Finish time]\label{lem:finish}
A team that starts at $s$ works for $T(s)-s=\rho(w(s))$ months, where $\rho(w)=\ln(1+g(1-\theta)w)/(g(1-\theta))$ for $\theta<1$ and $\rho(w)=w$ for $\theta=1$.
\end{lemma}

\subsection{A team alone}

A team alone gains from waiting if its project is large enough and is tied or costly to do.

\begin{corollary}[When to wait]\label{cor:when}
A team alone waits iff $\theta+\kappa>0$ and $W>W^*=1/(g(\theta+\kappa))$. (i) With $\theta=1$, $\kappa=0$ and tools that double every 18 months, $W^*$ is 26 months, the rule of \citet{gottbrath1999}. (ii) Portable work with free effort ($\theta=\kappa=0$) never waits. (iii) If doing the work teaches the team enough, $\theta\le-\kappa$, no project waits, however large.
\end{corollary}

A bigger job, a stronger lock-in and costlier effort all make the sleep longer. Faster progress works both ways: each month of waiting saves more, but the job also reaches the right size sooner.

\begin{proposition}[What makes the sleep longer]\label{prop:cs}
Let $z=gW(\theta+\kappa)>1$. Then $\sk$ strictly increases in $W$, $\theta$ and $\kappa$, and $\partial\sk/\partial g=(1-\ln z)/g^2$: faster progress lengthens the sleep if $z<e$ and shortens it if $z>e$. Over all $g$ the longest sleep is $W(\theta+\kappa)/e$. The run length $R^*$ strictly decreases in $g$ and $\kappa$.
\end{proposition}

In the example, the longest sleep at any speed is $24/e=8.8$ months, and the sleep at the observed speed, 8.7 months, is already close to it. For this job, faster AI would mean a shorter sleep.

The pace can also change while the team waits. The next result lets the smooth rate $g(t)$ vary over time, so that $A(t)=\exp\int_0^tg(u)\,du$.

\begin{proposition}[If the pace itself changes]\label{prop:pace}
Let $g(t)>0$ be differentiable with $\int_0^\infty g=\infty$ and $g'(t)/g(t)<g(t)$ for all $t$: the pace may fall, and it may grow more slowly than the tools do.
\begin{enumerate}[label=(\alph*),nosep,leftmargin=*]
\item \emph{Tied work}: the best start is the first moment $s$ at which the work left is at most $1/((1+\kappa)\,g(s))$ months, the size of Theorem~\ref{thm:solo} at the pace of the day.
\item \emph{Portable work}: if $\kappa=0$, start now. If $\kappa>0$, start at the first moment $s$ at which the progress during the run, $\int_s^{T(s)}g$, is at most $\ln((1+\kappa)/\kappa)$. If the team waits at all, the size at the start lies between $1/(\kappa g)$ at the highest and at the lowest pace during the run.
\item \emph{Tied work with releases} (Assumption~\ref{ass:releases}) at a bounded rate $\lambda(t)$: let $g_J(t)=\lambda(t)(1-\E[1/J])$. If $\lambda$ never rises, the best start is the first moment $s$ at which the work left is at most $1/((1+\kappa)\,g_J(s))$. If $\lambda$ can rise, it is never better to start before that moment.
\end{enumerate}
\end{proposition}

\subsection{Races}

We now take the race~\eqref{eq:race} with $\kappa>0$. Recall that $\so$ is the start with the earliest finish, that starting at $s$ instead of $\sk$ costs the rush $x(s)=C(s)-C(\sk)$, and that the rush budget is $m=C(\so)-C(\sk)$. A racing lab never starts before $\so$ or after $\sk$, because some start in between finishes no later and costs less. This turns the race into an auction in which the losers also pay.

\begin{lemma}[A race is an all-pay auction]\label{lem:reduction}
Starts outside $[\so,\sk]$ are strictly dominated; on $[\so,\sk]$, $T$ increases and $C$ decreases. With the rush $x(s)$ as the bid, the race is a two-player all-pay auction with prize $P$ and bids in $[0,m]$.
\end{lemma}

How far a race can push the labs depends on the speed of AI.

\begin{proposition}[Rush budget]\label{prop:budget}
Let $gW(\theta+\kappa)>1$, so that a lab alone would sleep. If $gW\theta>1$, so that even the earliest finish needs some sleep, then $m=M(\theta,\kappa)/g$ with
\begin{equation}\label{eq:M}
M(\theta,\kappa)=\ln\tfrac{\theta}{\theta+\kappa}+\tfrac{1+\kappa}{1-\theta}\ln\tfrac{\theta+\kappa}{\theta(1+\kappa)}\quad(0<\theta<1),\qquad M(1,\kappa)=\kappa-\ln(1+\kappa),
\end{equation}
so faster progress shrinks the budget, and both labs start at $\so$ for every prize above $2M/g$. If $gW\theta\le1$, then $\so=0$ and $m=C(0)-C(\sk)$, which starts from zero at $g=1/(W(\theta+\kappa))$, the speed at which sleeping begins to pay.
\end{proposition}

\begin{figure}[t]
\centering
\includegraphics{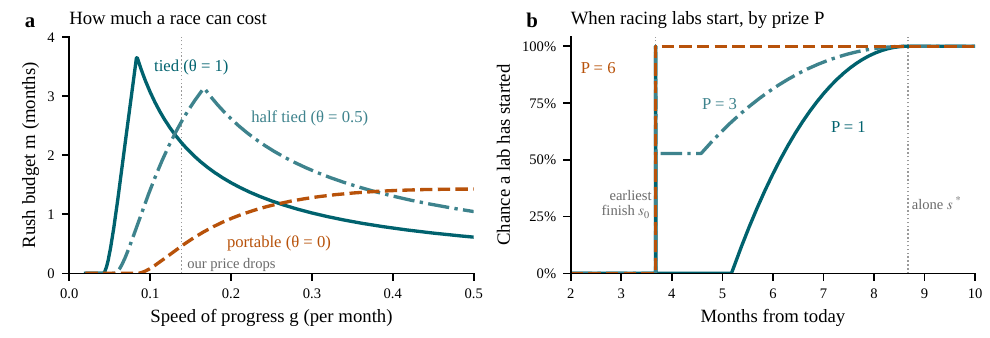}%
\caption{\textbf{How far a race pushes two labs.} A 12-month job with $\kappa=1$. (a) The rush budget $m$ (Proposition~\ref{prop:budget}). Both labs rush all the way to $\so$ if the prize is above $2m$. (b) Chance that a lab has started, for tied work at $g=0.14$ and a prize of 1, 3 or 6 months of delay (cases a, b and c of Theorem~\ref{thm:race}). A lab alone starts in month 8.7.}
\label{fig:race}
\end{figure}

Figure~\ref{fig:race}a shows both cases. For the tied job of the example, the budget is largest, 3.7 months, at $g=1/12$, and it is 2.2 months at the observed speed. For portable work it is 0.5 months at the observed speed. Figure~\ref{fig:race}b shows when the labs start for one prize in each case of Theorem~\ref{thm:race}.

More rivals do not waste more in total. As long as the budget is at least the prize, the labs together use up exactly the prize, however many they are.

\begin{proposition}[$N$ labs]\label{prop:N}
With $N$ labs and $m\ge P$, there is a symmetric equilibrium in which each lab's rush has distribution $(x/P)^{1/(N-1)}$ on $[0,P]$ \citep{hillman1989,baye1996}. The expected rush is $P$ in total, $P/N$ per lab and $PN/(2N-1)$ for the winner.
\end{proposition}

Would the labs rush less if they could watch each other? No. Suppose each lab sees at once when the other starts. A lab that starts in $[\so,\sk]$ cannot be overtaken, so the other lab has lost and does best to sleep until $\sk$. Starting first at $t$ therefore pays $L(t)=P-C(t)$, following pays $F=-C(\sk)$, and starting together at $t$ pays $B(t)=P/2-C(t)$.

\begin{theorem}[Watching the rival changes nothing]\label{thm:obs}
With observable starts and the strategies of \citet{fudenberg1985}: (a) if $m\ge P$, one lab starts at the date $t_P$ where $x(t_P)=P$, and the other at $\sk$; (b) if $P/2<m<P$, the labs randomize at $\so$: in each round, each lab that is still waiting starts with probability $2(1-m/P)$, until at least one has started; (c) if $m\le P/2$, both start at $\so$. Expected payoffs equal those of Theorem~\ref{thm:race}.
\end{theorem}

The training of a large model is a familiar case of fully tied work, because a run keeps the chips and the algorithms it starts with.

\begin{proposition}[Training-run length]\label{prop:train}
Let $\theta=1$ and $gW>1$. The cheapest run for a lab alone lasts $1/(g(1+\kappa))$ and the run with the earliest finish lasts $1/g$. Runs in a race lie between the two, and all last $1/g$ if $P>2(\kappa-\ln(1+\kappa))/g$.
\end{proposition}

\begin{figure}[t]
\centering
\includegraphics{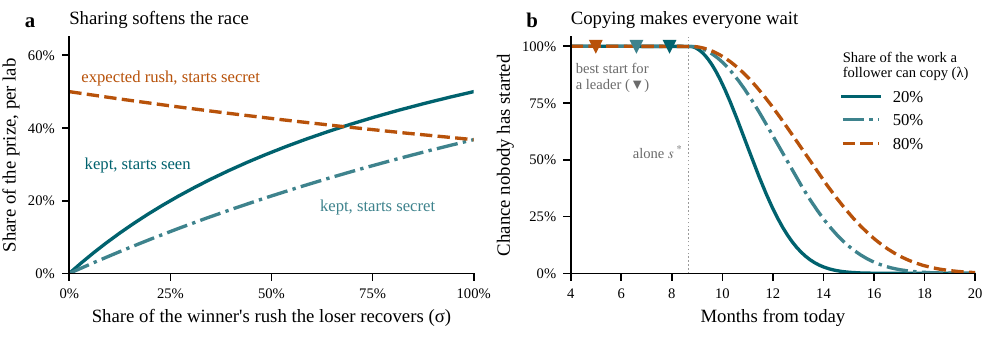}%
\caption{\textbf{Sharing softens a race, copying delays everyone.} (a) Share of the prize that each lab keeps, and its expected rush, when the loser recovers a share $\sigma$ of the winner's rush (Theorem~\ref{thm:spill}). (b) Chance that no team has started when a follower can copy a share $\lambda$ of the work (Theorem~\ref{thm:woa}), for a 12-month tied job with $\kappa=1$ and $g=0.14$. Triangles: the start of the first team that is best for both.}
\label{fig:info}
\end{figure}

For large training runs $1/g$ is about eight months: AI chips give 49\% more performance per dollar each year \citep{epochtrends}, and the compute needed to train a language model to a given level has halved about every eight months \citep{ho2024}, which together make $g=0.12$ per month. \citet{sevilla2022} first made this argument, with slower rates and a limit of 14 to 15 months, and Epoch AI now expects runs to stop getting longer at about nine months \citep{emberson2025}. These limits do not test our result, because they rest on the same argument. Real runs are shorter: those of GPT-4, Gemini 1.0 Ultra, Llama 3.1-405B and Grok 3 took about three months each \citep{emberson2024}.

\subsection{Sharing and copying}

A rush leaves things behind that the loser can use: papers, open weights, datasets, staff who move. Suppose the losing lab recovers a share $\sigma$ of the winner's rush \citep{baye2012}. Then losing hurts less, and the labs rush less.

\begin{theorem}[Sharing softens the race]\label{thm:spill}
Let $0<\sigma\le1$. (a) Secret starts, with $m\ge\bar x_\sigma:=P(1-e^{-\sigma})/\sigma$: in the symmetric equilibrium the rush has distribution $H_\sigma(x)=-\sigma^{-1}\ln(1-\sigma x/P)$ on $[0,\bar x_\sigma]$. Each lab keeps $P-\bar x_\sigma$, which increases in $\sigma$, and its expected rush is $P(\sigma-1+e^{-\sigma})/\sigma^2$, which decreases in $\sigma$. (b) Observable starts, with $m\ge P/(1+\sigma)$: the first lab starts where $x=P/(1+\sigma)$, and each lab keeps $\sigma P/(1+\sigma)$. (c) For every $\sigma$, $\sigma P/(1+\sigma)>P-\bar x_\sigma$: the labs keep more if they can watch each other.
\end{theorem}

If the loser recovers everything ($\sigma=1$), the expected rush falls from $P/2$ to $P/e$, or 37\% of the prize, with secret starts, and with observable starts each lab keeps half of the prize (Figure~\ref{fig:info}a). So openness helps twice: sharing results softens the race, and once results are shared, showing who has started leaves the labs with more of the prize.

Copying works the other way. Suppose there is no prize for being first, and a team that sees its rival start can reuse the rival's work, which cuts its own project to $W_\lambda=(1-\lambda)W$. When Celera sequenced the human genome, for example, it combined its own data with those of the public project \citep{venter2001}. Now each team would rather go second.

\begin{theorem}[Copying delays everyone]\label{thm:woa}
Let $P=0$, $0<\lambda<1$ and $\sk>0$, and let starts be observable. There is a symmetric subgame-perfect equilibrium with these properties. (a) No team starts before $\sk$. After $\sk$, as long as the other has not started, each team starts at rate
\begin{equation}\label{eq:hazard}
h(t)=\frac{C'(t;W)}{C(t;W)-C(t;W_\lambda)},
\end{equation}
and once one team has started, the other follows at once. (b) Each team earns $-C(\sk;W)$, as if copying were impossible: the wait uses up all that copying saves. (c) The first start comes after $\sk$ almost surely, while the start of the first team that minimizes the total cost of both comes before $\sk$.
\end{theorem}

In the example, a team alone starts in month 8.7. If a follower can copy between 20\% and 80\% of the work, the first start comes in month 11.3 to 13.6 on average, although both teams together would do best if the first started in month 7.9 to 5.0 (Figure~\ref{fig:info}b). Races make teams sleep too little; copying makes them sleep too much.

\FloatBarrier
\section{Proofs}
\label{app:proofs}

\paragraph{Proof of Lemma~\ref{lem:finish}.} For $\theta<1$, $\int_s^{s+R}q(t;s)\,dt=e^{g\theta s}\int_s^{s+R}e^{g(1-\theta)t}\,dt=e^{gs}\big(e^{g(1-\theta)R}-1\big)/(g(1-\theta))$. Setting this to $W$ gives $R=\rho(We^{-gs})$. For $\theta=1$, $q=e^{gs}$ and $R=We^{-gs}$. Then $C=T+\kappa R=s+(1+\kappa)R$. \qed

\paragraph{Proof of Theorem~\ref{thm:solo}.} With $w=We^{-gs}$, $dw/ds=-gw$ and $\rho'(w)=1/(1+g(1-\theta)w)$, so
\[
C'(s)=1-(1+\kappa)G(w),\qquad G(w)=\frac{gw}{1+g(1-\theta)w}.
\]
$G(w)$ is the run time that waiting saves per month. It is strictly increasing in $w$, and $w$ is strictly decreasing in $s$, so $C'$ is strictly increasing and $C$ strictly convex. $(1+\kappa)G(w)=1$ iff $gw(\theta+\kappa)=1$. If $\theta+\kappa\le0$, then $(1+\kappa)G(w)<(1+\kappa)/(1-\theta)\le1$ for every $w$, so $C'>0$ and $\sk=0$. Otherwise the unique root is $W^*=1/(g(\theta+\kappa))$, reached at $s=\ln(gW(\theta+\kappa))/g$. If $z\le1$, $W\le W^*$, so $C'(0)\ge0$ and $\sk=0$; if $z>1$ the root is positive and is the minimizer. Finally $R^*=\rho(W^*)=\ln(1+(1-\theta)/(\theta+\kappa))/(g(1-\theta))$, and for $\theta=1$, $R^*=W^*$. \qed

\paragraph{Proof of Theorem~\ref{thm:jump}.} Let $w_s=W/A(s)$ be the work left at $s$ for a team that has not started, in months with the tools of the day. It is constant between releases and falls to $w_s/J$ at each release. A team that starts at $s$ runs for a time $R$ that solves $\int_s^{s+R}(A(t)/A(s))^{1-\theta}dt=w_s$. Releases after $s$ do not depend on the past and come at the same rate, so given the past the expected run time is $V(w_s)$. Tools never get worse, so $V(w)\le w$. A start is a stopping time $\sigma$ of the releases, and we may take $\E[\sigma]<\infty$, since otherwise the cost is infinite. The expected cost is $\E[\sigma+(1+\kappa)V(w_\sigma)]$.

\emph{The rule.} At rate $\lambda$ a release changes $V(w_s)$ to $V(w_s/J)$, so $V(w_s)+\int_0^sG(w_u)\,du$ is a martingale. Up to $\sigma$ it is at most $W(1+\lambda\sigma)$, so optional stopping gives $\E[V(w_\sigma)]=V(W)-\E\int_0^\sigma G(w_s)\,ds$, and
\begin{equation}\label{eq:drift}
\E[C(\sigma)]=(1+\kappa)V(W)+\E\int_0^\sigma\big[1-(1+\kappa)G(w_s)\big]\,ds .
\end{equation}
The bracket is the expected cost of waiting a moment longer. By assumption it is at least $0$ exactly when $w_s\le W_J^*$. Since $w_s$ only falls, the bracket is negative up to the first moment when $w_s\le W_J^*$ and never negative after it, so the integral is smallest if the team stops at that moment. (This is the monotone case of optimal stopping; \citealp{chow1971,ross1983}.) Since $w_s$ changes only at releases, the moment is now or a release.

\emph{(a) Tied work.} Here $V(w)=w$, so $G(w)=\lambda w(1-\E[1/J])=g_Jw$, which increases and equals $1/(1+\kappa)$ at $w=1/(g_J(1+\kappa))$.

\emph{The slope of $V$.} While a team works, its remaining work falls by one month per month and is divided by $J^{1-\theta}$ at each release, so
\begin{equation}\label{eq:slope}
V(0)=0,\qquad V'(w)=1-\lambda\big(V(w)-\E[V(w/J^{1-\theta})]\big),
\end{equation}
which gives $V$, and then $G$, from $w=0$ upward. For given release dates, let $T_w$ be the finish time of a job of $w$ months started at $0$. A little more work at the end takes $1/A(T_w)^{1-\theta}$ months per month of work, so also $V'(w)=\E[A(T_w)^{-(1-\theta)}]$. $T_w$ rises with $w$, so $V'$ falls from $V'(0)=1$ and $V$ is concave.

\emph{(b) Portable work.} With $\theta=0$, \eqref{eq:slope} reads $V'=1-G$, so $G(w)=1-\E[1/A(T_w)]$. $G$ is continuous because $V$ is. For given release dates $1/A(T_w)$ never rises with $w$, and a larger job meets one more release with positive probability, so $G$ is strictly increasing. Finally $G(0)=0$, $G(w)<1$ for every $w$, and $G(w)\to1$ as $w\to\infty$ because then $T_w\to\infty$ and $A(T_w)\to\infty$ almost surely. So if $\kappa=0$ the bracket in~\eqref{eq:drift} is always positive and the team starts now, and if $\kappa>0$ there is exactly one size with $G(W_J^*)=1/(1+\kappa)$. For the bounds, $V$ is concave with slope between $V'(w)=1-G(w)$ and $1$ on $[0,w]$, so $w(1-\E[1/J])(1-G(w))\le V(w)-\E[V(w/J)]\le w(1-\E[1/J])$, which is $g_Jw(1-G(w))\le G(w)\le g_Jw$. At $G(w)=1/(1+\kappa)$ this reads $g_Jw\kappa\le1\le g_Jw(1+\kappa)$.

\emph{Link to Theorem~\ref{thm:solo}.} Since $1-1/x\le\ln x$ for $x>0$, $g_J\le\lambda\,\E[\ln J]$. If each release multiplies productivity by $J=e^{g/\lambda}$, then as $\lambda\to\infty$ we get $A(t)\to e^{gt}$, $V\to\rho$ of Lemma~\ref{lem:finish} and $G(w)\to gw\rho'(w)=gw/(1+g(1-\theta)w)$, the $G$ of Theorem~\ref{thm:solo}. \qed

\paragraph{Proof of Corollary~\ref{cor:when}.} By Theorem~\ref{thm:solo}, $\sk>0$ iff $z>1$, which needs $\theta+\kappa>0$ and is then $W>W^*$. For (i), $g=\ln2/18$ gives $W^*=18/\ln2\approx26.0$. (ii) and (iii) are cases of $\theta+\kappa\le0$. \qed

\paragraph{Proof of Proposition~\ref{prop:cs}.} With $K=W(\theta+\kappa)$, $\sk=\ln(gK)/g$ increases in $K$. $\partial\sk/\partial g=(1-\ln(gK))/g^2$, zero at $gK=e$ where $\sk=1/g=K/e$, positive below and negative above. $R^*\propto1/g$, and its numerator has derivative $1/(1+\kappa)-1/(\theta+\kappa)<0$ in $\kappa$ for $\theta<1$. \qed

\paragraph{Proof of Proposition~\ref{prop:pace}.} Write $\Lambda(t)=\int_0^tg$, so $w(s)=We^{-\Lambda(s)}$ and $w'=-gw$. In (a) and (b), $C(s)\ge s$, so $C$ cannot fall forever.

(a) $C(s)=s+(1+\kappa)w(s)$, so $C'(s)=1-(1+\kappa)g(s)w(s)$. Since $(gw)'=(g'-g^2)w<0$, $C'$ is strictly increasing, and the best start is the first $s\ge0$ with $(1+\kappa)g(s)w(s)\le1$.

(b) $T(s)$ solves $\int_s^Te^{\Lambda(t)}dt=W$, so $T'(s)=e^{-L(s)}$ with $L(s)=\Lambda(T(s))-\Lambda(s)>0$. As $C=(1+\kappa)T-\kappa s$, $C'(s)=(1+\kappa)e^{-L(s)}-\kappa$, which is positive if $\kappa=0$. Since $(\ln g)'<g$, $\ln(g(T)/g(s))<L$, so $L'(s)=g(T)e^{-L}-g(s)<0$. So $C'$ is strictly increasing, and it is non-negative iff $L(s)\le\ln((1+\kappa)/\kappa)$. If the team waits, $L=\ln((1+\kappa)/\kappa)$ at the start. With $x=\Lambda(t)-\Lambda(s)$, the work left is $w(s)=\int_s^Te^{\Lambda(t)-\Lambda(s)}dt=\int_0^Le^x/g\,dx$, which lies between $(e^L-1)/g$ at the highest and at the lowest pace, and $e^L-1=1/\kappa$.

(c) With a rate that depends on time, the argument for~\eqref{eq:drift} gives $\E[C(\sigma)]=(1+\kappa)W+\E\int_0^\sigma[1-(1+\kappa)g_J(s)w_s]\,ds$. Let $\sigma_0$ be the first moment at which the bracket is non-negative. Before $\sigma_0$ it is negative, so a team that would start earlier does better to wait until $\sigma_0$. If $\lambda$ never rises, $g_J(s)w_s$ never rises either, so the bracket stays non-negative after $\sigma_0$ and waiting longer does not help. \qed

\paragraph{Proof of Lemma~\ref{lem:reduction}.} By Theorem~\ref{thm:solo} with $\kappa=0$, $T$ strictly decreases on $[0,\so]$ and strictly increases on $[\so,\infty)$; $\so\le\sk$ because $gW\theta\le gW(\theta+\kappa)$; and $C$ strictly decreases on $[0,\sk]$ and increases after. If $s>\sk$, then $T(s)>T(\sk)$ and $C(s)>C(\sk)$, so $\sk$ wins at least as often for strictly less cost. If $s<\so$, continuity and $T(t)\ge t$ give $s'>\so$ with $T(s')=T(s)$, and $C(s')=(1+\kappa)T(s')-\kappa s'<C(s)$ because $\kappa>0$; equal finish times give equal outcomes, so $s$ is strictly dominated (by $\sk$ if $s'>\sk$). Strictly dominated strategies are never played in a Nash equilibrium. On $[\so,\sk]$, $x(s)$ is a continuous strictly decreasing bijection onto $[0,m]$ and $T(s_i)<T(s_j)\iff x_i>x_j$; substituting $C(s_i)=x_i+C(\sk)$ into~\eqref{eq:race} gives the all-pay payoffs. \qed

\paragraph{Proof of Theorem~\ref{thm:race}.} By Lemma~\ref{lem:reduction} the race is an all-pay auction with bids in $[0,m]$. Because $\sk>0$ and $\kappa>0$, Theorem~\ref{thm:solo} with $\kappa=0$ and with $\kappa$ gives $\so<\sk$, so $m>0$. Net payoffs are reported relative to $-C(\sk)$. (a) Against a uniform rival on $[0,P]$, a bid $x\le P$ earns $x-x=0$ and $x\in(P,m]$ earns $P-x<0$. (b) With $a=2m-P$ and $\alpha=2(1-m/P)$, the rival's CDF is $x/P$ on $[0,a]$, flat at $1-\alpha$ on $[a,m)$, with atom $\alpha$ at $m$. Bids in $[0,a]$ earn $0$; bids in $(a,m)$ earn $a-x<0$; the bid $m$ earns $P(1-\alpha)+P\alpha/2-m=0$. (c) Against $m$, bidding $m$ earns $P/2-m>0$ and $x<m$ earns $-x\le0$. In (a) and (b), $0=P\Pr(\text{win})-\E[x]$ with $\Pr(\text{win})=1/2$, so $\E[x]=P/2$. No case has an atom at $0$, so $s_i<\sk$ almost surely. Uniqueness among symmetric equilibria follows from the standard arguments for complete-information all-pay auctions with identical values \citep{baye1996} and caps \citep{che1998}. \qed

\paragraph{Proof of Proposition~\ref{prop:budget}.} With $w_0=1/(g\theta)$, $w_\kappa=1/(g(\theta+\kappa))$ and $s=\ln(W/w)/g$, $C=(\ln W-\ln w)/g+(1+\kappa)\ln(1+g(1-\theta)w)/(g(1-\theta))$, so
\[
gm=\ln\frac{w_\kappa}{w_0}+\frac{1+\kappa}{1-\theta}\Big[\ln\Big(1+\frac{1-\theta}{\theta}\Big)-\ln\Big(1+\frac{1-\theta}{\theta+\kappa}\Big)\Big],
\]
which simplifies to~\eqref{eq:M}. For $\theta=1$, $C(\so)=\so+(1+\kappa)/g$ and $C(\sk)=\sk+1/g$, so $gm=-\ln(1+\kappa)+\kappa$. $M>0$ because $\sk$ uniquely minimizes $C$ and $\so\neq\sk$. The claim on prizes is Theorem~\ref{thm:race}(c). If $gW\theta\le1$, Theorem~\ref{thm:solo} with $\kappa=0$ gives $\so=0$. As $g$ falls to $1/(W(\theta+\kappa))$, $\sk$ falls to $0$, so $m=C(0)-C(\sk)\to0$. \qed

\paragraph{Proof of Proposition~\ref{prop:N}.} Against $N-1$ rivals with CDF $G$, a bid $x\le P$ wins with probability $G(x)^{N-1}=x/P$ and earns $0$; higher bids earn $P-x<0$. The mean bid is $P/N$; the maximum of $N$ bids has CDF $(x/P)^{N/(N-1)}$ and mean $PN/(2N-1)$. \qed

\paragraph{Proof of Theorem~\ref{thm:obs}.} If a lab starts at $t\in[\so,\sk]$, any later start $s>t$ has $T(s)>T(t)$, so the follower cannot win and its best reply is $\sk$; this gives $L(t)=P-C(t)$ and $F=-C(\sk)$. Simultaneous starts at $t$ tie and yield $B(t)=P/2-C(t)$. No lab starts alone at $t<\so$, because waiting until $\sk$ guarantees at least $F$. If $x(t)\ge P$, the start at $t$ earns at most $P-C(t)\le F$ even if it wins. If $x(t)<P$, the rival can start at some $s'\in(t,\so]$, finish first and earn $P-C(s')>P-C(t)>F$, so it does, and the lab that started at $t$ earns $-C(t)<F$. On $[\so,\sk]$, $L-F=P-x(t)$ is continuous and strictly increasing, and $B-F=P/2-x(t)$.

(a) If $m\ge P$, $L<F$ before $t_P$ and $L>F$ after it, while $B(t_P)-F=-P/2<0$. This is the preemption structure of \citet{fudenberg1985}: in their equilibrium one firm adopts at the first date where $L=F$ and the other at its follower optimum, and payoffs are equalized at $F$. (b) If $P/2<m<P$, then $L(\so)>F>B(\so)$. In the Fudenberg--Tirole construction each lab starts at $\so$ with a probability $p$ per round that leaves the other indifferent between starting, worth $pB+(1-p)L$, and waiting, worth $pF+(1-p)V$, where $V$ is the value of the next round. This gives $V=F$ and $p=(L-F)/(L-B)=(P-m)/(P/2)=2(1-m/P)$. (c) If $m\le P/2$, $B(\so)\ge F$ and both start at $\so$, earning $P/2-C(\so)$. Payoffs therefore equal $-C(\sk)$ in (a) and (b) and $P/2-C(\so)$ in (c), as in Theorem~\ref{thm:race}. In (a) the first lab's rush is $x(t_P)=P$, the largest rush in Theorem~\ref{thm:race}(a). \qed

\paragraph{Proof of Theorem~\ref{thm:spill}.} (a) $H_\sigma$ is continuous with density $1/(P-\sigma x)$, finite because $\sigma\bar x_\sigma=P(1-e^{-\sigma})<P$, and $H_\sigma(\bar x_\sigma)=1$. Relative to $-C(\sk)$, a bid $x\le\bar x_\sigma$ earns $U(x)=PH_\sigma(x)-x+\sigma\int_x^{\bar x_\sigma}y\,dH_\sigma(y)$ with $U'(x)=H_\sigma'(x)(P-\sigma x)-1=0$, so $U\equiv U(\bar x_\sigma)=P-\bar x_\sigma$; bids above $\bar x_\sigma$ earn $P-x<P-\bar x_\sigma$. The mean bid is $\int_0^{\bar x_\sigma}x/(P-\sigma x)\,dx=(P-\bar x_\sigma)/\sigma=P(\sigma-1+e^{-\sigma})/\sigma^2$. The function $(1-e^{-\sigma})/\sigma$ is strictly decreasing, so what a lab keeps increases in $\sigma$. For $h(\sigma)=(\sigma-1+e^{-\sigma})/\sigma^2$, $h'=k/\sigma^3$ with $k=2-\sigma-(\sigma+2)e^{-\sigma}$, $k(0)=0$ and $k'=(1+\sigma)e^{-\sigma}-1<0$, so the mean bid decreases. (b) With observable starts, $L(t)=P-x(t)-C(\sk)$ and $F(t)=\sigma x(t)-C(\sk)$, so $L-F=P-(1+\sigma)x(t)$ vanishes at $x=P/(1+\sigma)$; at that date a joint start is worse than following (by $P/2$ if tied labs share nothing, and by $P/(2(1+\sigma))$ if the loser of a coin flip recovers $\sigma x$), so the argument of Theorem~\ref{thm:obs}(a) applies and each lab keeps $F+C(\sk)=\sigma P/(1+\sigma)$. (c) $\sigma/(1+\sigma)>1-(1-e^{-\sigma})/\sigma$ is equivalent to $(1+\sigma)(1-e^{-\sigma})>\sigma$, i.e.\ $e^\sigma>1+\sigma$. \qed

\paragraph{Proof of Theorem~\ref{thm:woa}.} Write $C_1(t)=C(t;W)$, $C_\lambda(t)=C(t;W_\lambda)$, and let $s_\lambda^*$ be the solo optimum for $W_\lambda$. By Theorem~\ref{thm:solo}, $s_\lambda^*<\sk$ when $\sk>0$. If the rival leads at $t\ge\sk$, the follower's best reply is to start at $\max(t,s_\lambda^*)=t$, so $L(t)=-C_1(t)$ and $F(t)=-C_\lambda(t)$, with $F-L=C_1-C_\lambda>0$ because $C$ increases in $W$. Let the rival's start-time CDF be $H$, with $H=0$ on $[0,\sk)$ and rate $h$ from~\eqref{eq:hazard} afterwards. A plan to lead at $t\ge\sk$ is worth $V(t)=\int_{\sk}^tF\,dH+(1-H(t))L(t)$, and
\[
V'(t)=(1-H(t))\big[h(t)(F(t)-L(t))+L'(t)\big]=0,
\]
so $V\equiv L(\sk)=-C_1(\sk)$ on $[\sk,\infty)$. A plan to lead at $t<\sk$ is worth $L(t)<L(\sk)$ because $C_1$ is strictly decreasing there. Hence every $t\ge\sk$ is a best reply, also in the game that remains at any later date when nobody has started, so $H$ gives a subgame-perfect equilibrium; since $C_1'(t)\to1$ and $C_1-C_\lambda\to0$, $\int h=\infty$ and $H\to1$. The rate $h$ is $0$ at $\sk$, so there is no atom there and the first start is after $\sk$ almost surely. Total cost when a leader starts at $s\ge s_\lambda^*$ is $C_1(s)+C_\lambda(s)$, whose derivative at $\sk$ is $C_\lambda'(\sk)>0$, so the cost-minimizing leader start is strictly before $\sk$. The structure is that of a complete-information war of attrition \citep{hendricks1988}. \qed

\paragraph{Proof of Proposition~\ref{prop:train}.} Since $gW>1$, both $\so$ and $\sk$ are positive. By Theorem~\ref{thm:solo}, the run length of a lab alone is $1/(g(1+\kappa))$, and the fastest-finish start $\so$ is Theorem~\ref{thm:solo} with $\kappa=0$, giving run length $1/g$. In the race, starts lie in $[\so,\sk]$ (Lemma~\ref{lem:reduction}), and for $\theta=1$ the run length $We^{-gs}$ decreases in $s$, so run lengths lie between the two bounds. Full rushing occurs iff $P>2m$ with $m=(\kappa-\ln(1+\kappa))/g$ (Proposition~\ref{prop:budget}). \qed

\FloatBarrier
\needspace{10\baselineskip}
\section{Numerical Verification and Experimental Details}
\label{app:verify}

We checked the results by computer, against brute-force search or simulation. The code is in the accompanying archive.
\begin{itemize}
\item \emph{Theorem~\ref{thm:solo} and Appendix~\ref{app:model}.} In 2{,}000 random draws of $(g,W,\theta,s)$, adding up a team's output day by day as in Assumption~\ref{ass:project} gives the finish month of Lemma~\ref{lem:finish} to within $10^{-6}$ months. Over 3{,}000 random draws of $(g,W,\theta,\kappa)$, brute-force optimization matches~\eqref{eq:rule} within $2\times10^{-6}$ months and the run length $R^*$ within $10^{-11}$. The sign of $\partial\sk/\partial g$ matches Proposition~\ref{prop:cs} in all 2{,}000 draws with $z>1$, and the longest sleep over a grid of speeds matches $W(\theta+\kappa)/e$.
\item \emph{Theorem~\ref{thm:jump}.} We draw the release rate, the distribution of $J$ and $\kappa$ at random and solve the stopping problem by value iteration on a grid of job sizes. In 200 draws for tied work, the team should start exactly when $w\le W_J^*$, with the size within the 0.2\% grid step of part~(a). The same holds in 200 draws for portable work, with $G$ computed from~\eqref{eq:slope}, and all 200 sizes lie within the bounds of part~(b). In 40 of these cases, 40{,}000 simulated runs of a job of size $W_J^*$ give a mean run time and a mean of $1/A$ at the finish within 2.5 standard errors of $V$ and $V'$. In another 200 draws with a random $\theta$ between 0 and 1 and releases that divide the work by at most 20, $G$ increases with $w$, so the condition of the theorem holds, and the size is again right to within the grid step. With our price drops, $G$ increases at every $\theta$ from 0.05 to 0.95 in steps of 0.05, for jobs of up to 120 months. $G$ need not increase if releases are huge: if each divides the work by 100 and $\theta=1/3$, it rises to 1.56 and falls back to 1.40. The rule still holds there, because $1/(1+\kappa)\le1$ and $G$ never falls at a level of 1 or less. The same is true in all of 63 patterns with one release size (dividing the work by 10 to $10^6$, $\theta$ from 0.02 to 0.9) and 200 random mixtures of release sizes up to $10^6$.
\item \emph{Proposition~\ref{prop:pace}.} For (a) and (b) we draw 200 random paces each, growing, falling or uneven, and search for the best start by brute force: it matches the rule to within the 0.01-month grid, and the size of portable work lies within the bounds of (b). For (c) we solve the stopping problem backward in time for random release sizes. In 20 cases with a falling rate the size matches $1/((1+\kappa)\,g_J(t))$ to within the 0.5\% grid step at months 0, 12 and 24. In 20 cases with a rising rate it is never larger, and at least 84\% as large. The size of 6.0 months in Section~\ref{sec:backtest} comes from the same calculation with our price drops, with a steady rate after the third year; with $\kappa=1$ it is 3.0 instead of 3.6. If price drops become 50\% more frequent each year instead, the sizes are 6.4 and 3.2.
\item \emph{Races: Theorems~\ref{thm:race} and~\ref{thm:spill}, Propositions~\ref{prop:budget} and~\ref{prop:N}.} Against each equilibrium strategy, every start that the strategy uses earns the same and no other start earns more, on grids of 4{,}001 points (Theorem~\ref{thm:race}) and 41 points (Theorem~\ref{thm:spill}). For the example job and prizes of 1, 3 and 6 months, we turn 6{,}000 bids per lab back into start and finish dates: the higher bid finishes first in every draw. The rush budget matches $M/g$ within $10^{-11}$ in 2{,}000 draws. For 2, 3, 5 and 10 labs, 400{,}000 simulated races give every bid a payoff within 0.003 of zero for a prize of 2, and the total, average and winning rush of Proposition~\ref{prop:N} to within 0.5\%.
\item \emph{The race with releases (Figure~\ref{fig:racing}).} Both labs see the same releases, in 60{,}000 simulated futures. Each picks a start size between 2 and 12 months without seeing the other's choice, and equal finish dates share the prize. We compute the mean cost of each size and its chance of finishing before every other size. Up to a term that a lab cannot influence, the payoffs are those of a symmetric zero-sum game, so a linear program gives the equilibrium. No rule of the form ``start at size $h$ or in month $d$, whichever comes first'' does better against it. Half-tied work lies in between: with $\kappa=1$ the average start moves from month 7.3 alone to 5.6 for a prize of 12 months, and the rush uses up at most 5\% of the prize. With $\kappa=0.5$, portable work starts now once the prize is worth a month, and the average start of tied and half-tied work moves by less than half a month.
\item \emph{Theorems~\ref{thm:obs} and~\ref{thm:woa}.} At the computed start of the first lab, $L-F$ is zero to $10^{-14}$, and with sharing the labs keep more if starts are observable on a 2{,}000-point grid of $\sigma$. In the waiting game of the example, the value of starting first varies by less than $10^{-4}$ months over the 30 months after $\sk$, and every earlier start is worse.
\item \emph{Test on past prices.} The best start in hindsight is searched over a 0.02-month grid up to each history's last observation together with every price-drop date, since starting exactly at a drop can be best. The rates for a history exclude every history from the same source (for Epoch AI, the same benchmark). The smooth and release rules start at the first observed price that makes the job small enough, or when the source ends if none does.
\end{itemize}

\section{Data Details}
\label{app:data}

\begin{table*}[!htbp]
\centering
\footnotesize
\caption{\textbf{Data.} All sources are public. A price path is the cheapest price of a fixed capability (a benchmark score) over time. Coverage gives the dates of runs, prices or submissions; a path can start earlier, because we date an Aider run by its model's release when that is known (Appendix~\ref{app:paths}).}
\label{tab:inventory}
\begin{tabularx}{\textwidth}{@{}>{\raggedright\arraybackslash}p{3.2cm}>{\raggedright\arraybackslash}X>{\raggedright\arraybackslash}p{3.3cm}>{\raggedright\arraybackslash}p{3.0cm}>{\raggedright\arraybackslash}p{2.3cm}@{}}
\toprule
Source & What it measures & Records used & Coverage & Used for\\
\midrule
METR Time Horizon 1.1 & task length a model completes with 50\% success & 26 models; 24{,}008 task runs & Feb 2019--Apr 2026 & growth\\
Epoch AI inference prices & cheapest price of a fixed benchmark score & 14 paths, 74 prices & Mar 2023--Feb 2025 & growth, backtest\\
Epoch AI cost per task (2026) & score and cost per task of a model at several budgets & 9 benchmarks; 23 paths & Nov 2023--Aug 2026 & pace by period\\
Aider polyglot leaderboard & pass rate and cost of a full benchmark run & 69 runs; 8 paths & Dec 2024--Oct 2025 & growth, backtest\\
Aider code-editing leaderboard & pass rate and cost of a full benchmark run & 98 runs; 4 paths & Nov 2023--Dec 2024 & growth, backtest\\
SWE-bench Verified leaderboard & share of 500 real GitHub issues resolved; agent, model, cost & 180 submissions (47 generic agent); 8 paths & Oct 2023--Feb 2026 & growth, backtest, shelf life\\
Terminal-Bench 2.0 results & share of tasks in a command line resolved & 55 pairs of agent and model & Jan 2026 & lock-in of scaffolds\\
llm-prices.com history & list prices per token & 9 vendor files & -- & checked; too few dated changes\\
\bottomrule
\end{tabularx}
\end{table*}

\begin{table*}[!htbp]
\centering
\footnotesize
\caption{\textbf{The rules on all 34 price histories} (374 cases per row). ``Pays'': share of cases in which the best start in hindsight beats starting now by more than 1\%. ``Best'': its mean saving, in \% of the cost of starting now. For each rule: share of the best saving captured in \%, with the 95\% interval from redrawing whole benchmarks, and the share of cases at least as good as starting now. Most captured in bold.}
\label{tab:backtest}
\setlength{\tabcolsep}{4pt}
\begin{tabular}{@{}rrrrrrrrrr@{}}
\toprule
& & & & \multicolumn{2}{c}{Fixed date} & \multicolumn{2}{c}{Smooth rule} & \multicolumn{2}{c@{}}{Release rule}\\
\cmidrule(lr){5-6}\cmidrule(lr){7-8}\cmidrule(l){9-10}
$\theta$ & $\kappa$ & Pays & Best & Captured & As good & Captured & As good & Captured & As good\\
\midrule
$1$ & $0$ & 51\% & 26.4 & 27 ($-$4 to 41) & 67\% & 55 (0 to 80) & 84\% & \textbf{71} (56 to 78) & 92\%\\
$1$ & $0.5$ & 61\% & 34.4 & 40 (13 to 53) & 67\% & 69 (30 to 86) & 85\% & \textbf{79} (69 to 83) & 92\%\\
$1$ & $1$ & 67\% & 40.2 & 47 (25 to 57) & 65\% & 72 (38 to 87) & 84\% & \textbf{82} (74 to 86) & 92\%\\
$0.5$ & $0$ & 41\% & 8.8 & 9 ($-$23 to 21) & 69\% & \textbf{59} (4 to 80) & 87\% & 56 (45 to 61) & 95\%\\
$0.5$ & $0.5$ & 59\% & 20.3 & 31 (11 to 42) & 79\% & \textbf{69} (37 to 83) & 88\% & \textbf{69} (65 to 72) & 97\%\\
$0.5$ & $1$ & 67\% & 28.6 & 41 (22 to 52) & 80\% & 76 (50 to 87) & 89\% & \textbf{77} (73 to 80) & 98\%\\
$0$ & $0$ & 0\% & 0.0 & \multicolumn{6}{c}{all three rules start now}\\
$0$ & $0.5$ & 55\% & 10.0 & 12 ($-$13 to 29) & 88\% & \textbf{61} (51 to 68) & 95\% & 52 (49 to 56) & 98\%\\
$0$ & $1$ & 67\% & 19.4 & 26 (2 to 43) & 83\% & \textbf{73} (58 to 80) & 94\% & 70 (65 to 75) & 97\%\\
\bottomrule
\end{tabular}
\end{table*}

\begin{table}[!htbp]
\centering
\footnotesize
\caption{\textbf{Time saved by project size}, fully tied work: mean saving over the 34 price histories, in \% of the cost of starting now (negative: the rule costs more). Always: always wait for the next cheaper model.}
\label{tab:backtestsize}
\setlength{\tabcolsep}{4pt}
\begin{tabular}{@{}rrrrrrrrrrr@{}}
\toprule
& \multicolumn{5}{c}{Only the finish date counts ($\kappa=0$)} & \multicolumn{5}{c@{}}{Effort as costly as delay ($\kappa=1$)}\\
\cmidrule(lr){2-6}\cmidrule(l){7-11}
Months & Best & Release & Smooth & Fixed & Always & Best & Release & Smooth & Fixed & Always\\
\midrule
0.5 & 0 & 0 & 0 & 0 & $-$784 & 0 & 0 & 0 & 0 & $-$365\\
1 & 0 & 0 & 0 & 0 & $-$365 & 2 & 0 & 0 & 0 & $-$155\\
2 & 2 & 0 & 0 & 0 & $-$155 & 11 & 0 & $-$51 & $-$10 & $-$50\\
3 & 7 & 0 & 0 & 0 & $-$85 & 19 & 0 & $-$11 & $-$18 & $-$16\\
4 & 11 & 0 & $-$51 & $-$10 & $-$50 & 27 & 2 & 13 & $-$6 & 2\\
6 & 19 & 0 & $-$11 & $-$18 & $-$16 & 39 & 30 & 32 & 3 & 19\\
8 & 27 & 2 & 13 & $-$6 & 2 & 50 & 45 & 45 & 17 & 28\\
12 & 39 & 30 & 32 & 3 & 19 & 62 & 59 & 61 & 38 & 37\\
16 & 50 & 45 & 45 & 17 & 28 & 70 & 68 & 69 & 52 & 41\\
24 & 62 & 59 & 61 & 38 & 37 & 78 & 77 & 76 & 63 & 46\\
36 & 73 & 71 & 71 & 55 & 43 & 84 & 83 & 82 & 69 & 48\\
\bottomrule
\end{tabular}
\end{table}

\paragraph{Raw files.} We downloaded the raw files on 18 December 2026 (UTC) from public repositories: METR's \texttt{eval-analysis-public}, the Aider and SWE-bench leaderboards, and \texttt{llm-prices}. Their addresses and SHA-256 hashes are in \texttt{data/raw/INVENTORY.csv}. We copied Epoch AI's price paths and METR's published horizons from their web pages in December 2026, into \texttt{data/epoch\_price\_frontiers.csv} and \texttt{data/metr\_th11.csv}. The cost data of Epoch AI's 2026 study come from its public repository, downloaded on 22 December 2026. The Terminal-Bench 2.0 results are Table~2 of \citet{merrill2026}, copied into \texttt{data/terminal\_bench2\_table2.csv}. The file \texttt{README.md} lists the scripts in the order in which to run them.

\subsection{Price paths}
\label{app:paths}

Table~\ref{tab:paths} lists the 34 paths. A path starts when a model first reaches a level on a benchmark, and gains a record each time a cheaper model reaches the same level. For Epoch AI, the level is the score of the named model. We dropped Aider runs with a reported cost of zero. We date an Aider run by the earliest of the run date, the release date the leaderboard gives (code-editing leaderboard only) and a release date written in the model's name (e.g.\ \texttt{claude-3-5-sonnet-20241022}).

To count how often prices drop, we follow each path to the end of its source, not only to its last price drop: December 2024 for Aider's code-editing leaderboard, February 2025 for Epoch AI, October 2025 for Aider polyglot and February 2026 for SWE-bench. Stopping at the last drop would leave out the quiet months after it and make drops look 28\% more frequent than they are.

\emph{Histories to July 2026} (Table~\ref{tab:pace}). Epoch AI's 2026 study \citep{emberson2026plunging} gives the score and the cost per task of each model it ran, at several budgets and levels of effort. We take the run with the largest budget for each model and level of effort, on nine benchmarks: AIME, chess puzzles, GPQA Diamond, Mystery Game Puzzles, FrontierMath Tiers 1--3 and Tier 4, SimpleQA, SWE-bench Verified and MATH level 5. A history starts when a model first gets 25, 50 or 75\% of the way from guessing to a perfect score, and ends with the release of the last model tested: late July or 2 August 2026 for six benchmarks, June for SimpleQA and SWE-bench, October 2025 for MATH. These 23 histories and the 20 from Aider and SWE-bench make 43. We leave out 24 of the study's 222 models, most of them small open models, because it gives no release date for them. SWE-bench is in both sources, with different runs; the intervals treat it as one benchmark. With levels every 10 points, $1/g_J$ is 6.0 months in 2024, 9.9 in 2025, 8.8 in 2026 and 8.6 since 2024. The trend for skills of the same age comes from a Poisson regression of the monthly price cut on time, with separate levels for histories of up to 6, 6 to 12 and over 12 months; without them, the pace changes by $-16$\% a year ($-47$ to $+20$\%).

\begin{table}[!htbp]
\centering
\footnotesize
\caption{\textbf{The 34 price paths.} Records: number of prices. Span: months from the first to the last price. Watched: months from the first price to the end of the source. Prices are in US dollars, per million tokens for Epoch AI and per full benchmark run for the others. Fall: first price over last.}
\label{tab:paths}
\setlength{\tabcolsep}{4.5pt}
\begin{tabular}{@{}llrcrrrrr@{}}
\toprule
Benchmark & Level & Records & Start & Span & Watched & First price & Last price & Fall\\
\midrule
\multicolumn{9}{@{}l}{\emph{Epoch AI (level: score of the named model)}}\\
GPQA Diamond & GPT-4 Turbo & 6 & 2023-11 & 13.2 & 15.0 & 15.00 & 0.12 & 125\\
GPQA Diamond & GPT-4-0314 & 6 & 2023-03 & 21.0 & 22.8 & 37.50 & 0.12 & 312\\
GPQA Diamond & GPT-4o-2024-05 & 4 & 2024-05 & 7.0 & 8.8 & 7.50 & 0.12 & 62\\
HumanEval & GPT-4-0314 & 7 & 2023-03 & 16.3 & 22.8 & 37.50 & 0.10 & 375\\
LMSys Arena & GPT-4 Turbo & 5 & 2023-11 & 10.6 & 15.0 & 15.00 & 0.13 & 115\\
LMSys Arena & GPT-4-0314 & 6 & 2023-03 & 18.7 & 22.8 & 37.50 & 0.07 & 536\\
LMSys Arena & GPT-4o-2024-05 & 5 & 2024-05 & 8.8 & 8.8 & 7.50 & 0.18 & 42\\
MATH 5 & GPT-4 Turbo & 6 & 2023-11 & 13.2 & 15.0 & 15.00 & 0.12 & 125\\
MATH 5 & GPT-4-0613 & 5 & 2023-06 & 18.0 & 19.8 & 37.50 & 0.12 & 312\\
MATH 5 & GPT-4o-2024-05 & 4 & 2024-05 & 7.0 & 8.8 & 7.50 & 0.12 & 62\\
MATH-500 & GPT-4 Turbo & 6 & 2023-11 & 13.2 & 15.0 & 15.00 & 0.12 & 125\\
MATH-500 & GPT-4o-2024-05 & 4 & 2024-05 & 7.0 & 8.8 & 7.50 & 0.12 & 62\\
MMLU & GPT-4 Turbo & 5 & 2023-11 & 15.0 & 15.0 & 15.00 & 0.18 & 83\\
MMLU & GPT-4-0314 & 5 & 2023-03 & 22.8 & 22.8 & 37.50 & 0.18 & 208\\
\addlinespace
\multicolumn{9}{@{}l}{\emph{Aider polyglot (level: share of tasks passed)}}\\
Aider polyglot & $\geq$10\% & 4 & 2024-08 & 4.6 & 13.9 & 7.03 & 0.34 & 21\\
Aider polyglot & $\geq$20\% & 3 & 2024-08 & 4.6 & 13.9 & 7.03 & 0.34 & 21\\
Aider polyglot & $\geq$30\% & 3 & 2024-09 & 3.4 & 12.7 & 18.58 & 0.34 & 55\\
Aider polyglot & $\geq$40\% & 2 & 2024-10 & 2.1 & 11.4 & 13.29 & 0.34 & 39\\
Aider polyglot & $\geq$50\% & 4 & 2024-10 & 11.4 & 11.4 & 13.29 & 0.88 & 15\\
Aider polyglot & $\geq$60\% & 3 & 2024-10 & 11.4 & 11.4 & 13.29 & 0.88 & 15\\
Aider polyglot & $\geq$70\% & 3 & 2025-04 & 5.6 & 5.6 & 19.64 & 0.88 & 22\\
Aider polyglot & $\geq$80\% & 3 & 2025-06 & 2.6 & 3.9 & 49.88 & 10.37 & 5\\
\addlinespace
\multicolumn{9}{@{}l}{\emph{Aider code editing (level: share of tasks passed)}}\\
Aider code editing & $\geq$40\% & 4 & 2023-03 & 18.8 & 21.7 & 0.48 & 0.05 & 9\\
Aider code editing & $\geq$50\% & 4 & 2023-03 & 18.8 & 21.7 & 0.48 & 0.05 & 9\\
Aider code editing & $\geq$60\% & 5 & 2023-03 & 16.4 & 21.3 & 16.27 & 0.10 & 166\\
Aider code editing & $\geq$70\% & 2 & 2024-06 & 1.1 & 6.0 & 3.63 & 0.10 & 37\\
\addlinespace
\multicolumn{9}{@{}l}{\emph{SWE-bench Verified with mini-SWE-agent (level: share of issues resolved)}}\\
SWE-bench Verified & $\geq$20\% & 8 & 2024-11 & 12.4 & 15.2 & 765.57 & 14.04 & 55\\
SWE-bench Verified & $\geq$30\% & 4 & 2025-02 & 9.2 & 12.1 & 177.31 & 14.04 & 13\\
SWE-bench Verified & $\geq$40\% & 4 & 2025-02 & 9.2 & 12.1 & 177.31 & 14.04 & 13\\
SWE-bench Verified & $\geq$50\% & 6 & 2025-02 & 9.2 & 12.1 & 177.31 & 14.04 & 13\\
SWE-bench Verified & $\geq$60\% & 3 & 2025-05 & 6.3 & 9.2 & 185.73 & 14.04 & 13\\
SWE-bench Verified & $\geq$65\% & 5 & 2025-05 & 8.7 & 9.2 & 565.64 & 36.64 & 15\\
SWE-bench Verified & $\geq$70\% & 6 & 2025-09 & 4.5 & 4.9 & 279.17 & 36.64 & 8\\
SWE-bench Verified & $\geq$75\% & 3 & 2025-11 & 2.6 & 3.1 & 376.95 & 36.64 & 10\\
\bottomrule
\end{tabular}
\end{table}
\FloatBarrier

\subsection{METR task lengths}

Table~\ref{tab:data} lists the published METR values used in Figure~\ref{fig:growth}b. ``Record'' marks models whose 50\% horizon exceeded every earlier model at release.

\begin{table}[!htbp]
\centering
\footnotesize
\caption{METR Time Horizon 1.1 data (minutes).}
\label{tab:data}
\begin{tabular}{@{}llrrc@{}}
\toprule
Model & Release & 50\% horizon & 80\% horizon & Record\\
\midrule
\texttt{gpt2} & 2019-02-14 & 0.05 & 0.01 & yes \\
\texttt{davinci\_002} & 2020-05-28 & 0.14 & 0.06 & yes \\
\texttt{gpt\_3\_5\_turbo\_instruct} & 2022-03-15 & 0.60 & 0.26 & yes \\
\texttt{gpt\_4} & 2023-03-14 & 3.99 & 0.89 & yes \\
\texttt{gpt\_4\_1106} & 2023-11-06 & 4.04 & 0.78 & yes \\
\texttt{claude\_3\_opus} & 2024-03-04 & 3.95 & 0.64 &  \\
\texttt{gpt\_4\_turbo} & 2024-04-09 & 3.73 & 0.93 &  \\
\texttt{gpt\_4o} & 2024-05-13 & 6.99 & 1.27 & yes \\
\texttt{claude\_3\_5\_sonnet\_20240620} & 2024-06-20 & 11.40 & 1.67 & yes \\
\texttt{o1\_preview} & 2024-09-12 & 20.33 & 4.42 & yes \\
\texttt{claude\_3\_5\_sonnet\_20241022} & 2024-10-22 & 20.52 & 2.60 & yes \\
\texttt{o1} & 2024-12-05 & 38.83 & 7.09 & yes \\
\texttt{claude\_3\_7\_sonnet} & 2025-02-24 & 60.39 & 12.09 & yes \\
\texttt{o3} & 2025-04-16 & 119.73 & 29.98 & yes \\
\texttt{claude\_4\_opus} & 2025-05-22 & 100.37 & 20.43 &  \\
\texttt{claude\_4\_1\_opus} & 2025-08-05 & 100.47 & 23.46 &  \\
\texttt{gpt\_5} & 2025-08-07 & 203.01 & 38.31 & yes \\
\texttt{gemini\_3\_pro} & 2025-11-18 & 224.33 & 54.14 & yes \\
\texttt{gpt\_5\_1\_codex\_max} & 2025-11-19 & 223.71 & 50.63 &  \\
\texttt{claude\_opus\_4\_5} & 2025-11-24 & 292.99 & 49.43 & yes \\
\texttt{gpt\_5\_2} & 2025-12-11 & 352.25 & 66.00 & yes \\
\texttt{claude\_opus\_4\_6} & 2026-02-05 & 718.81 & 69.87 & yes \\
\texttt{gpt\_5\_3\_codex} & 2026-02-05 & 349.53 & 54.74 &  \\
\texttt{gemini\_3\_1\_pro} & 2026-02-19 & 384.15 & 89.80 &  \\
\texttt{gpt\_5\_4} & 2026-03-05 & 341.74 & 53.88 &  \\
\texttt{claude\_mythos\_preview\_early} & 2026-04-07 & 1044.78 & 185.91 & yes \\
\bottomrule
\end{tabular}
\end{table}
\FloatBarrier

\subsection{SWE-bench classification}

The generic agent is every Verified entry run with mini-SWE-agent \citep{minisweagent2025} (47 runs of 42 models), dated by its model's release; a model with several runs counts with its best. Every other entry is a specialized system. Systems built on their own trained weights are classed as fine-tuned: SWE-Llama, Lingma SWE-GPT, SWE-Fixer, Nebius, Llama3-SWE-RL, SWE-agent-LM, Co-PatcheR, Skywork-SWE, MCTS-Refine, DeepSWE and R2E-Gym, EntroPO, FrogBoss and FrogMini (21 entries); they are compared with generic-agent runs of open-weight models (Qwen, Llama, Kimi, GLM, gpt-oss, MiniMax, DeepSeek, Devstral). The other 112 entries are scaffolds. Model names were matched after removing case, spaces and punctuation and merging a few aliases (\texttt{code/shelf\_life.py}).

\paragraph{Shelf lives.} The main sample starts on 12 November 2024, when the first model that was later run with the generic agent came out. Systems submitted earlier could not have been matched at the time, and the wait for that first model would count as shelf life. Intervals come from redrawing teams 4{,}000 times. For scaffolds, the median is 2.8 months in the main sample, 3.8 if a match needs two points more, 2.6 if two points less are enough, 3.4 if only versions of mini-SWE-agent before 2.0 count, and 3.8 with all 112 scaffolds. For fine-tuned systems against open-weight models it is 1.8 in the main sample and in the first and third of these checks, and 3.9 with all 21.

\paragraph{Lock-in of scaffolds.} Scaffold edges use the 35 scaffold entries whose model also has a generic-agent score. To estimate $\theta$, we regress the log of the share a scaffold leaves unsolved on the log of the share the generic agent leaves unsolved with the same model, with a separate level for each scaffold; the slope is $1-\theta$. The data are the seven SWE-bench scaffolds submitted with at least two such models, and the 29 runs of Terminus~2, OpenHands, Claude Code, Codex CLI and Gemini CLI in Table~2 of \citet{merrill2026} whose model was also run with mini-SWE-agent. The slope is 1.04 on SWE-bench (0.52--1.34, redrawing scaffolds), 1.03 on Terminal-Bench (0.73--1.21, redrawing models) and 1.04 (0.74--1.25) together.

\subsection{Hand-picked cases}

Table~\ref{tab:casesfull} gives the dates, scores and sources behind Table~\ref{tab:cases}, transcribed in December 2026 (\texttt{data/specialist\_vs\_general.csv}; \texttt{code/cases.py}). Sources: Codex \citep{chen2021}; GPT-4 \citep{openai2023}; BloombergGPT \citep{wu2023} as reported by \citet{li2023}; Med-PaLM 2 \citep{singhal2023}; Medprompt \citep{nori2023}; OSWorld \citep{xie2024}, OSWorld-Verified \citep{xlang2025,yutori2026}; Agent S2 \citep{agashe2025}; Claude Sonnet 4.5 \citep{anthropic2025}; RoboLab-120 and real-robot trials \citep{bagherieh2026}; OpenEvidence and Gemini 3.1 Pro \citep{vishwanath2026}; AlphaProof \citep{deepmind2024imo,hubert2025} and Gemini Deep Think \citep{luong2025imo}; RoboDojo \citep{chen2026robodojo,zhang2026astra}; $N_0$-TWAM \citep{neote2026twam} and GPT-6 Astra on UniVTAC \citep{wang2026tactile}; PhAIL \citep{arkhangelskiy2026phail}; $\pi_{0.5}$ \citep{pi05}. Each row pairs a specialist with the first general system we found reported above it, so the month gap is an upper bound; for the robotics rows the general system was first measured, not necessarily first better, after the dates shown. The cases were chosen to illustrate the mechanism and are not a random sample.

\begin{table*}[!htbp]
\centering
\footnotesize
\caption{\textbf{Specialists overtaken by general models, by area.} A purpose-built system, then a general system reported to beat it on the same benchmark. Score in \% (IMO: share of the 42 points). Mo.: months from the specialist's release (RoboDojo: the benchmark's release) to the general system's release, an upper bound on the time to be overtaken; for the real-robot rows the general system was first measured later, not necessarily first better. --: no date. $^\dagger$Original OSWorld for the specialist, OSWorld-Verified for the general model. Hand-picked, not a sample; sources in Table~\ref{tab:casesfull}.}
\label{tab:cases}
\setlength{\tabcolsep}{5pt}
\begin{tabular}{@{}lllrlrr@{}}
\toprule
Area & Benchmark & Specialist & Score & General system & Score & Mo.\\
\midrule
Coding & HumanEval & Codex-12B & 28.8 & GPT-4 & 67.0 & 20.2\\
Finance & ConvFinQA & BloombergGPT & 43.4 & GPT-4 & 76.5 & $-$0.5\\
Medicine & MedQA & Med-PaLM 2 & 86.5 & GPT-4+Medprompt & 90.2 & 6.4\\
 & MedQA-500 & OpenEvidence & 89.6 & Gemini 3.1 Pro & 97.4 & --\\
Mathematics & IMO & AlphaProof + AG2 & 66.7 & Gemini Deep Think & 83.3 & 11.9\\
Computer use & OSWorld-V & OpenAI CUA & 31.3 & Claude Sonnet 4 & 43.9 & 3.9\\
 & OSWorld$^\dagger$ & Agent S2 & 34.5 & Claude Sonnet 4.5 & 61.4 & 5.9\\
Robotics & RoboLab-120 & Best VLA & 49.2 & AMP1 agent & 85.6 & --\\
 & Real robot & $\pi_{0.5}$ & 27.8 & AMP1 agent & 96.3 & 18.5\\
 & RoboDojo-Sim & Hy-Embodied-0.5 & 8.8 & GPT-6 Astra & 22.5 & 2.0\\
 & UniVTAC & $N_0$-TWAM & 84.6 & GPT-6 Astra & 93.8 & 1.3\\
 & PhAIL & $\pi_{0.5}$ & 51.7 & GPT-6.2 Astra & 81.1 & 18.9\\
 & PhAIL & $\pi_{0.5}$ & 51.7 & Claude Fable 5.2 & 60.9 & 18.6\\
\bottomrule
\end{tabular}
\end{table*}

\begin{table*}[!htbp]
\centering
\scriptsize
\caption{Details of the cases in Table~\ref{tab:cases}.}
\label{tab:casesfull}
\setlength{\tabcolsep}{2.5pt}\renewcommand{\arraystretch}{0.85}\rowcolors{2}{}{ruaaccent!5}
\begin{tabularx}{\textwidth}{@{}>{\raggedright\arraybackslash}p{1.8cm}>{\raggedright\arraybackslash}p{2.25cm}lr>{\raggedright\arraybackslash}p{2.25cm}lr>{\raggedright\arraybackslash}X@{}}
\toprule
Benchmark & Specialist & Released & Score & General system & Released & Score & Sources and notes\\
\midrule
HumanEval, pass@1 (\%) & Codex-12B (fine-tuned on GitHub code) & 2021-07-07 & 28.8 & GPT-4 (general LLM, 0-shot) & 2023-03-14 & 67.0 & Chen et al. 2021 (arXiv:2107.03374); OpenAI 2023 (arXiv:2303.08774), Table 2\\
ConvFinQA dev, accuracy (\%) & BloombergGPT (50B, pretrained on financial text) & 2023-03-30 & 43.4 & GPT-4 (general LLM, 0-shot) & 2023-03-14 & 76.5 & Wu et al. 2023, as reported by Li et al. 2023; Li et al. 2023 (EMNLP Industry); general model released first\\
MedQA US 4-option, accuracy (\%) & Med-PaLM 2 (instruction-tuned on MedQA) & 2023-05-16 & 86.5 & GPT-4 + Medprompt (general LLM, general prompting) & 2023-11-28 & 90.2 & Singhal et al. 2023 (arXiv:2305.09617); Nori et al. 2023 (arXiv:2311.16452), Table 1\\
MedQA, 500 USMLE-style items, accuracy (\%) & OpenEvidence (clinical AI tool built on medical literature) & n/a & 89.6 & Gemini 3.1 Pro (general LLM with search) & n/a & 97.4 & Vishwanath et al. 2026 (Nature Medicine); Vishwanath et al. 2026; clinical tools queried Sept 2025 to Feb 2026, general models Feb 2026; HealthBench 62.6 vs 88.0 (GPT-5.2)\\
IMO, share of 42 points (\%) & AlphaProof + AG2 (formal RL prover and geometry system; human translation to Lean; up to 3 days) & 2024-07-25 & 66.7 & Gemini Deep Think (general model in natural language, within 4.5 h) & 2025-07-21 & 83.3 & Google DeepMind 2024; Hubert et al. 2026 (Nature); Luong and Lockhart 2025; IMO 2024 vs IMO 2025 problems; 28/42 vs 35/42\\
OSWorld-Verified (\%) & OpenAI CUA (RL-trained computer-use model) & 2025-01-23 & 31.3 & Claude Sonnet 4 (general LLM) & 2025-05-22 & 43.9 & OSWorld-Verified leaderboard (yutori.com/leaderboards/osworld-verified); XLANG, Introducing OSWorld-Verified (2025-07-28); both from the OSWorld-Verified re-evaluation (2025-07-28); CUA at its best step budget (50)\\
OSWorld (\%) & Agent S2 (specialist grounding experts) & 2025-04-01 & 34.5 & Claude Sonnet 4.5 (general LLM) & 2025-09-29 & 61.4 & Agashe et al. 2025 (arXiv:2504.00906), Table 1; Anthropic, Sonnet 4.5 announcement; specialist: 50 steps, original; general: Verified, 100 steps\\
RoboLab-120, simulation, success (\%) & Best VLA (trained VLA, BiMind v0.5) & n/a & 49.2 & AMP1 + Gemini 4 Argon (frontier model writing code, zero-shot) & 2026-11-06 & 85.6 & Bagherieh et al. 2026 (arXiv:2611.09892); Bagherieh et al. 2026; VLA release date not given\\
12 real tasks $\times$ 9 trials, success (\%) & $\pi_{0.5}$ (trained VLA) & 2025-04-22 & 27.8 & AMP1 (frontier model writing code, zero-shot) & 2026-11-06 & 96.3 & Bagherieh et al. 2026, Table 1; Bagherieh et al. 2026, Table 1; first measured, not first surpassed\\
RoboDojo, 42 simulated two-arm tasks, average success (\%) & Hy-Embodied-0.5-VLA (trained VLA, best policy at the benchmark's release) & 2026-07-05 & 8.8 & GPT-6 Astra (frozen general model choosing gripper targets, zero-shot) & 2026-09-03 & 22.5 & Chen et al. 2026 (arXiv:2607.04434); Zhang et al. 2026 (arXiv:2609.24170); best trained policy by 10 Sept 2026: DM0.5, 19.34; GPT-6 Astra stopped on the real robots after unsafe actions\\
UniVTAC, 5 visuo-tactile tasks, mean success (\%) & $N_0$-TWAM (tactile world-action model, pretrained on 128 H800 GPUs, one policy per task) & 2026-07-26 & 84.6 & GPT-6 Astra (frozen general model as tactile policy, 40 demonstrations summarized as text) & 2026-09-03 & 93.8 & NeoteAI and Fudan TEAI 2026 (arXiv:2607.23783), as reported by Wang et al. 2026; Wang et al. 2026 (arXiv:2610.28457), Table 2; the sibling N0-VTLA (96.2) stays ahead\\
PhAIL, 266 real DROID instructions, completion (\%) & $\pi_{0.5}$ (trained VLA, best of four VLAs) & 2025-04-22 & 51.7 & GPT-6.2 Astra (frozen general model choosing wrist poses, zero-shot) & 2026-11-17 & 81.1 & Physical Intelligence 2025 (arXiv:2504.16054); Arkhangelskiy et al. 2026 (arXiv:2612.16633); first measured, not first surpassed; multi-step tasks: all systems at or below 37\\
PhAIL, 266 real DROID instructions, completion (\%) & $\pi_{0.5}$ (trained VLA, best of four VLAs) & 2025-04-22 & 51.7 & Claude Fable 5.2 (frozen general model choosing wrist poses, zero-shot) & 2026-11-09 & 60.9 & Physical Intelligence 2025 (arXiv:2504.16054); Arkhangelskiy et al. 2026 (arXiv:2612.16633); first measured, not first surpassed\\
\bottomrule
\end{tabularx}
\end{table*}
\FloatBarrier

\end{document}

%% file: preamble.tex
\usepackage{multicol}
\usepackage{titletoc}

\usepackage{graphicx}
\usepackage{float}
\usepackage{microtype}

\usepackage[square,numbers,sort&compress]{natbib}

\usepackage{subcaption}
\usepackage{booktabs}
\usepackage{multirow}
\usepackage{makecell}
\usepackage{array}
\usepackage{tabularx}

\usepackage{amsmath}
\usepackage{amssymb}
\usepackage{amsfonts}
\usepackage{mathtools}
\usepackage{amsthm}
\usepackage{bm}

\usepackage{enumitem}
\usepackage{url}
\usepackage{fontawesome5}

\usepackage[capitalise,noabbrev]{cleveref}


\newcommand{\sk}{s^{*}}
\newcommand{\so}{s_{0}}
\newcommand{\E}{\mathbb{E}}

\newtcolorbox{answerbox}[1][Answer]{
  enhanced, colback=ruaaccent!5, colframe=ruaaccent!80!black,
  boxrule=0.6pt, arc=2mm, left=8pt, right=8pt, top=6pt, bottom=6pt,
  fonttitle=\bfseries\small, title={#1}, unbreakable
}

\newtcolorbox{defbox}[1][Definition]{
  enhanced, colback=white, colframe=ruaaccent!60,
  boxrule=0.5pt, arc=2mm, left=8pt, right=8pt, top=6pt, bottom=6pt,
  fonttitle=\bfseries\small\color{ruaaccent}, coltitle=ruaaccent,
  colbacktitle=white, title={#1}, attach boxed title to top left={yshift=-2mm, xshift=4mm},
  boxed title style={boxrule=0pt, colframe=white}
}

\newtheorem{theorem}{Theorem}
\newtheorem{lemma}{Lemma}
\newtheorem{proposition}{Proposition}
\newtheorem{corollary}{Corollary}
\theoremstyle{definition}
\newtheorem{assumption}{Assumption}
\theoremstyle{remark}

\newif\iftoc \tocfalse
\titlecontents{section}[1.6em]{\addvspace{1.5pt}\bfseries}%
  {\contentslabel{1.6em}}{\hspace*{-1.6em}}{\hfill\contentspage}
\titlecontents{subsection}[3.9em]{}%
  {\contentslabel{2.3em}}{}{\titlerule*[0.5pc]{.}\contentspage}
\makeatletter
\newcommand{\papercontents}{%
  \section*{Contents}%
  \begingroup\small\raggedright\setlength{\columnsep}{1.6em}%
  \begin{multicols}{2}\@starttoc{toc}\end{multicols}%
  \endgroup\medskip}
\makeatother